\documentclass[10pt,twocolumn,letterpaper]{article}
\ifdefined\pdfminorversion\pdfminorversion=7\fi
\usepackage[T1]{fontenc}
\usepackage[pagenumbers]{cvpr}
\usepackage{array}
\definecolor{cvprblue}{rgb}{0.21,0.49,0.74}
\usepackage[breaklinks,colorlinks,allcolors=cvprblue]{hyperref}
\hypersetup{
  pdftitle={TTT-Scene: Persistent Scene Memory for Real-Time Interactive 4D Scene Generation},
  pdfauthor={YiPeng Chen, Zhichao Ye, Xiaoyu Zhang, Donghui Shen, Chaoran Tian, Zhenzhou Fan, Guofeng Zhang, Haomin Liu}
}
\title{TTT-Scene: Persistent Scene Memory\\for Real-Time Interactive 4D Scene Generation}
\author{%
  YiPeng Chen$^{1}$\qquad Zhichao Ye$^{2}$\qquad
  Xiaoyu Zhang$^{2}$\qquad Donghui Shen$^{2}$\\[3pt]
  Chaoran Tian$^{1}$\qquad Zhenzhou Fan$^{1}$\qquad
  Guofeng Zhang$^{1,2,\dagger}$\qquad Haomin Liu$^{2}$}
\makeatletter
\renewcommand{\@maketitle}{%
  \begingroup
  \centering
  {\fontsize{17}{20}\selectfont\bfseries\@title\par}
  \vspace{10pt}
  {\large\@author\par}
  \vspace{6pt}
  $^{1}$State Key Laboratory of CAD\&CG, Zhejiang University\quad
  $^{2}$InSpatio\par
  \vspace{2pt}
  {\small $^{\dagger}$Corresponding author.\par}
  \vspace{4pt}
  \url{https://inspatio.github.io/ttt-scene/}\par
  \endgroup
  \vspace{8pt}
  \noindent\begin{minipage}{\textwidth}
\captionsetup{type=figure}
\centering
\includegraphics[width=0.9\linewidth]{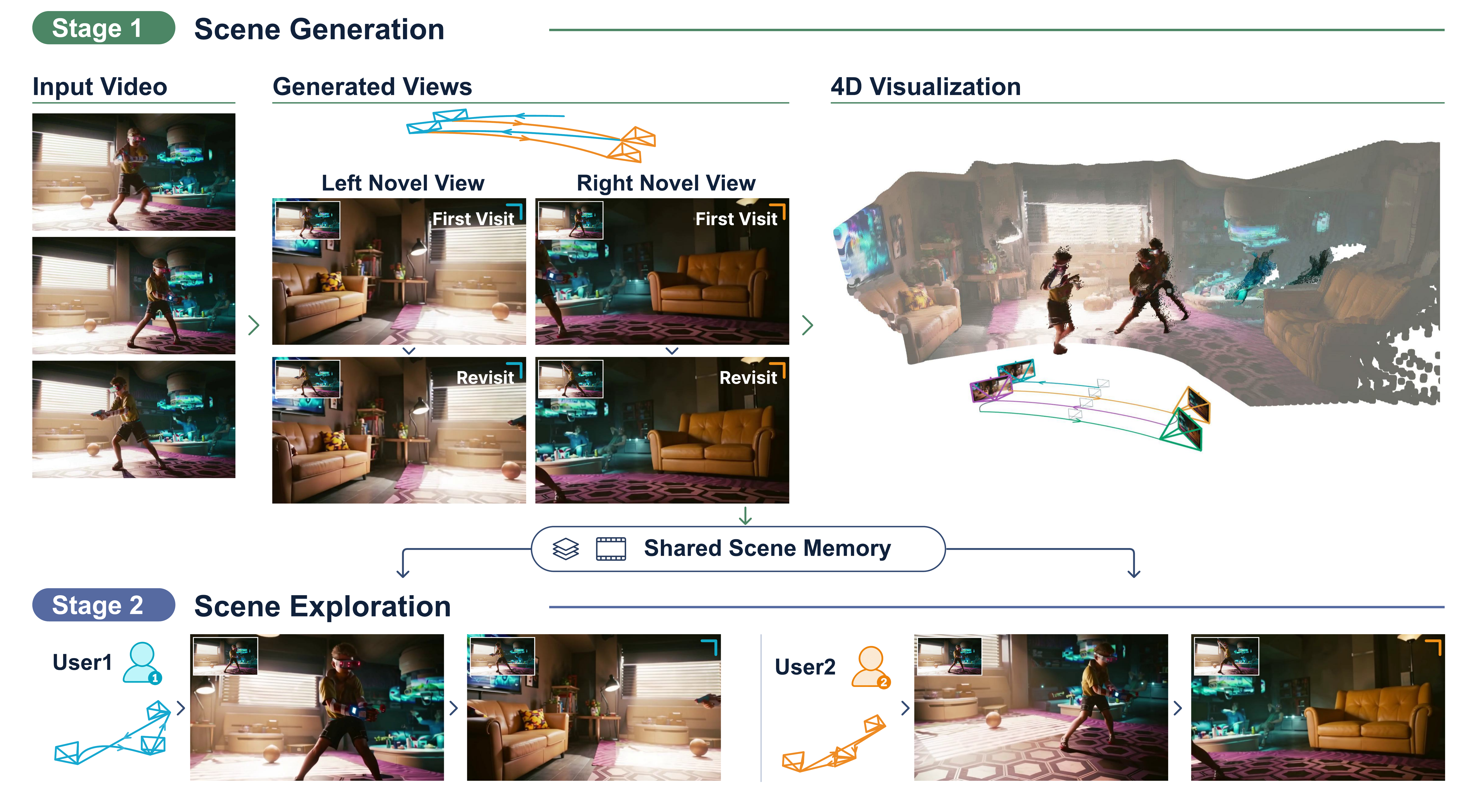}
\caption{\textbf{(1) Consistent exploration and revisits.}
Given a dynamic reference video and camera controls, TTT-Scene explores beyond the video's original field of view.
In \emph{Generated Views}, the two columns show different target views, and the top and bottom rows show the first visit and revisit, with consistent backgrounds as the subject moves.
Insets show time-aligned reference frames.
The upper-right point cloud, reconstructed after generation, visualizes the scene and the subject at different times.
\textbf{(2) Persistent Scene Memory.}
After exploration, TTT-Scene saves its fixed-size TTT state and retains the generated frames as a shared initial history.
The saved state and history can be reused for later visits or shared with other users.
The \emph{User1} and \emph{User2} panels in Stage 2 show two independent inference branches that inherit this state and history to explore the same scene along different camera paths.
Cyan and orange corner markers identify corresponding target views across the original exploration and subsequent branches, showing consistent backgrounds when the saved memory is reused.}
\label{fig:teaser}
\end{minipage}
\par\vspace{0pt}
}
\makeatother
\renewcommand{\dbltopfraction}{0.98}
\renewcommand{\dblfloatpagefraction}{0.70}
\renewcommand{\textfraction}{0.02}
\makeatletter
\renewcommand\paragraph{\@startsection{paragraph}{4}{\z@}{6pt plus 2pt minus 1pt}{-1em}{\normalfont\normalsize\bfseries}}
\makeatother
\begin{document}
\onecolumn
\maketitle
\vspace{2pt}
\begin{center}
\begin{minipage}{0.95\textwidth}
{\centering\large\bfseries Abstract\par}
\vspace{5pt}
\noindent Real-time interactive exploration from a reference image or video requires persistent scene memory to preserve generated content as the camera moves away and returns. Existing memory mechanisms can still alter previously generated objects, layouts, and appearances upon revisiting, even when relevant historical observations remain accessible. We introduce TTT-Scene, a scene memory method that combines persistent test-time training (TTT) states with retrieval-based history attention to retain details of generated scenes and dynamic subjects. TTT continually accumulates scene information in fixed-size states, while history attention retrieves earlier generated frames under a fixed budget based on camera-frustum coverage. The two pathways jointly refine features at every generator layer. With four-step distillation, TTT-Scene enables real-time exploration of static and dynamic scenes conditioned on reference images or videos. Saved TTT states and generated frames support subsequent revisits and can be shared with other users for independent exploration of the same scene. On a scene-revisiting benchmark constructed from the RealEstate10K test split with three types of camera trajectories, TTT-Scene outperforms ten evaluated baselines on all four aggregate revisit-consistency metrics, with controlled ablations supporting its memory design.
\par
\end{minipage}
\end{center}
\twocolumn
\setlength{\abovedisplayskip}{6pt plus 2pt minus 1pt}
\setlength{\belowdisplayskip}{6pt plus 2pt minus 1pt}
\setlength{\abovedisplayshortskip}{3pt plus 1pt}
\setlength{\belowdisplayshortskip}{3pt plus 1pt}
\section{Introduction}
Real-time interactive video generation enables users to explore a scene from a reference image or video by controlling the camera~\cite{he2024cameractrl,bai2025recammaster}. Central to this experience is a scene that persists throughout exploration: generated views must remain consistent with both the reference input and content synthesized during exploration. As the camera moves beyond the reference field of view, the model synthesizes previously unobserved objects and spaces. If this content changes when the camera leaves and returns, users can no longer perceive successive views as observations of the same scene. Persistent scene memory is therefore essential for coherent interactive exploration. With a video reference, the system must additionally follow the input dynamics while maintaining consistent scene layout and background appearance (Fig.~\ref{fig:teaser}).

Transformer-based video diffusion models use attention to incorporate reference inputs and historical context, and support continued exploration through autoregressive generation. Retaining the keys and values of all historical features provides access to earlier observations, but the associated cache and attention costs grow with the generated sequence. Recent methods retrieve historical frames, organize spatial representations, or update compressed memory states to access earlier scene information while controlling context costs~\cite{sun2025worldplay,shen2026lyra2,qian2026matrixgame35,wu2026infinite,zhu2026sana}. However, these methods can still alter previously generated objects, layouts, and appearances upon revisiting. In particular, even when retrieved historical frames contain the original scene content, the model may generate results that are inconsistent with those observations.

Linear attention compresses historical context into a fixed-size state, providing a way to continually accumulate scene information~\cite{yang2024gated,munkhdalai2024infini}. TTT-Video~\cite{dalal2025tttvideo} applies test-time training (TTT) memory to long video generation, but does not investigate persistent scene memory for real-time camera exploration. SANA-WM~\cite{zhu2026sana} uses Gated DeltaNet (GDN) for camera-controllable world modeling, interleaving linear attention and softmax attention at different depths. However, this use of linear attention is suboptimal for scene revisiting.

We propose \textbf{TTT-Scene}, which combines persistent TTT states with retrieval-based history attention to accurately retain details of generated scenes and dynamic subjects with fixed inference overhead. Specifically, TTT continually writes information from completed autoregressive chunks into a fixed-size state, allowing earlier scene information to influence subsequent generation after it leaves the recent context. History attention selects earlier generated frames based on camera-frustum coverage under a fixed retrieval budget, providing direct historical observations for the current target views. The two pathways jointly contribute to feature updates at every layer to preserve the layout, structure, and appearance of scenes synthesized during exploration. The saved TTT states and generated frames can be reused for subsequent revisits or shared with other users, allowing them to independently explore the same scene. On a scene-revisiting benchmark built from RealEstate10K~\cite{zhou2018stereo} with three types of camera trajectories, TTT-Scene outperforms the ten evaluated baseline systems in aggregate revisit consistency. Controlled ablations further support our design.

Our main contributions are as follows:
\begin{itemize}
    \item We introduce TTT-Scene, a novel scene memory method that combines persistent TTT states with retrieval-based history attention to accurately retain details of generated scenes and dynamic subjects with fixed inference overhead.

    \item We build a system for real-time exploration of static and dynamic scenes conditioned on reference images or videos. The dynamic scene context generated during each exploration can be saved for subsequent revisits or shared with other users, enabling them to independently explore the same scene.

    \item On a RealEstate10K scene-revisiting benchmark with three types of camera trajectories, our method outperforms the ten evaluated baseline systems in aggregate revisit consistency, with controlled ablations further supporting our design.
\end{itemize}
\section{Related Work}
\paragraph{Controllable and Autoregressive Video Generation.}
Camera-controlled video generation follows target trajectories through pose conditioning and geometry-aware attention~\cite{wang2024motionctrl,he2024cameractrl,zheng2024cami2v}, with geometric caches and input-video rendering anchoring synthesis to observations~\cite{ren2025gen3c,bai2025recammaster}. Diffusion forcing, autoregressive distillation, generated-history training, and bounded caches enable sustained rollouts~\cite{chen2024diffusionforcing,yin2025causvid,huang2025selfforcing,yang2026longlive}. InSpatio-World, LingBot-World 2.0, and EchoWM extend these capabilities to interactive exploration~\cite{inspatio2026world,gao2026lingbotworld2,zhang2026echowm}, using temporal context and cache management to support continued generation. Consistent revisits additionally require scene information beyond the active context, motivating our persistent scene-memory design.

\paragraph{Memory Mechanisms in Long-Horizon Scene Generation.}
Memory mechanisms preserve access to scene information beyond the recent temporal window. Historical-view retrieval and context reconstruction provide one route to this goal. WorldMem stores frames with camera poses and timestamps~\cite{xiao2025worldmem}, while Context as Memory, VMem, WorldExplorer, and DreamX-World select historical views for subsequent generation~\cite{yu2025context,li2025vmem,schneider2025worldexplorer,team2026dreamxworld}. HY-WorldPlay reconstructs historical context and adjusts temporal positions to retain access to geometrically relevant observations~\cite{sun2025worldplay}. Such access does not itself ensure content preservation, which also depends on how current generation features query and use the retrieved observations.

Geometry-backed spatial memories additionally use explicit geometry to organize and access historical evidence. The point-cloud memories of Wu et al.\ and Spatia preserve a spatial reference~\cite{wu2025spatialmemory,zhao2026spatia}, while Matrix-Game 3.5 retrieves explicit 3D patches~\cite{qian2026matrixgame35}. Lyra 2.0 retains per-frame geometry to retrieve relevant historical views and establish dense history-to-target correspondences~\cite{shen2026lyra2}. Alaya-EVOKE maintains an external, camera-indexed geometric world-state bank and renders retrieved scene content into the target view; its teacher additionally combines distant-frame retrieval with a linear-attention global state~\cite{yin2026evoke}. A complementary route represents history through compressed latents or persistent states. Infinite-World recursively compresses historical latents into a fixed-budget hierarchical memory~\cite{wu2026infinite}. Video generators with persistent states combine an evolving state with frame-local attention or history conditioning~\cite{po2025longcontext,savov2025statespacediffuser}. Other designs focus on how generation accesses context: MemLearner uses query tokens in shallow generator layers~\cite{yu2026memlearner}, while CaR retrieves compressed historical context through camera-aware attention~\cite{peng2026car}. However, those evaluated systems can still exhibit changes in previously generated scene layout, structure, and appearance on revisits. By combining fixed-size TTT memory with historical frame retrieval, our method better preserves these scene properties.

\paragraph{Linear Attention and Memory Design.}
In language modeling, causal linear attention compresses historical context into fixed-size memory states. Gated DeltaNet (GDN) uses gated delta-rule updates~\cite{yang2024gated}. Infini-attention and Titans combine persistent memory with attention~\cite{munkhdalai2024infini,behrouz2025titans}, while Mamba-2's attention hybrids distribute them across depth~\cite{dao2024transformers}. TTT uses expressive neural-network parameters as adaptive memory states~\cite{sun2024ttt}. For video generation, VideoSSM combines sliding-window attention with gated delta-rule memory~\cite{yu2025videossm}, and TTT-Video applies TTT to long-video generation~\cite{dalal2025tttvideo}, without studying persistent scene memory for real-time camera exploration. SANA-WM~\cite{zhu2026sana} directly applies linear-attention memory to camera-controlled world modeling, compressing history through frame-wise GDN and interleaving softmax-attention layers across depth. However, our controlled experiments show that this strategy is suboptimal for scene revisiting.

\begin{figure*}[!t]
\centering
\vspace{-1mm}
\includegraphics[width=0.95\linewidth]{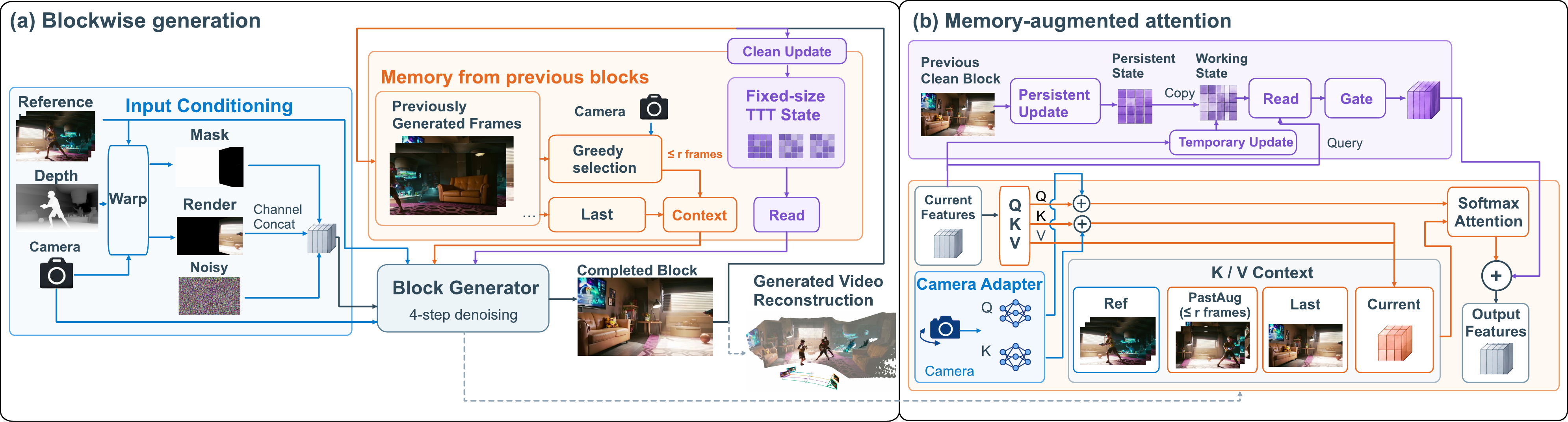}
\caption{\textbf{Overview.}
\textbf{(a)} Four-step blockwise generation combines reference features, camera conditioning (target-view renders, masks, and relative poses), and scene memory carried across blocks. TTT accumulates generated scene information in a fixed-size persistent state, while historical retrieval supplies earlier frames selected under a fixed budget to cover target views.
\textbf{(b)} At every generator layer, TTT memory (purple) and historical attention (orange) process the same incoming features in parallel; their projected outputs are summed. 
}
\label{fig:pipeline}
\vspace{-2mm}
\end{figure*}

\section{Method}
\label{sec:method}
\subsection{Overview}
We start from a video diffusion transformer~\cite{wang2025wan} that generates latent blocks $Z_{1:B}$ sequentially along a target camera trajectory. Let $\mathcal C_b$ collect the text, image or video reference, reference depth, and camera conditions for block $b$, and let $\mathcal W_b$ denote the bounded cache of recent completed context. At diffusion time $\tau$, the current noisy block follows the conditional flow
\begin{equation}
 \frac{\mathrm d Z_{b,\tau}}{\mathrm d\tau}
 =v_\theta\!\left(
 Z_{b,\tau},\tau\mid\mathcal C_b,\mathcal W_b
 \right).
 \label{eq:window_generator}
\end{equation}
Each block is denoised from $Z_{b,1}\sim\mathcal N(0,I)$ to $\widehat Z_b=Z_{b,0}$; its completed features then update the recent cache for the next block.

Reference conditioning provides an image-to-video or video-to-video interface through two paths. Reference features enter attention directly. In parallel, reference RGB is warped to the target views using depth and camera geometry; the encoded render and packed validity mask are concatenated with the noisy latent block~\cite{inspatio2026world}. Camera motion also enters attention through relative rotation and translation $(R,t)$ measured from the first reference frame. Learned adapters produce residuals for the current softmax queries and keys: $Q_{\rm cur}=\operatorname{RoPE}(\bar Q_{\rm cur})+\phi_Q(R,t)$ and $K_{\rm cur}=\operatorname{RoPE}(\bar K_{\rm cur})+\phi_K(R,t)$, where $\bar Q,\bar K$ are the projected and normalized queries and keys before rotary encoding~\cite{yin2026scope}. 

The reference anchors the supplied scene, while $\mathcal W_b$ connects adjacent blocks. Content synthesized outside the reference can nevertheless leave this window, removing direct access to its earlier realization when the camera returns. We extend this generator with a fixed-size TTT memory state and a fixed budget of previously generated frames selected to cover the target views, as shown in Fig.~\ref{fig:pipeline}.

\subsection{Scene Memory}
\paragraph{Historical retrieval.}
We select historical context directly from previously generated latent frames. Before generating a new block, we use the latest completed frame (Last) to initialize coverage of the block's target camera frusta. We greedily select up to $r$ distinct older frames to cover the target views as broadly as possible, prioritizing the least-covered target views and regions newly exposed along the block's camera path. Coverage is estimated from camera intrinsics and poses by projecting frustum samples into historical views. The selected frames, indexed by $\mathcal I_b$, form PastAug together with their camera and conditioning information. At layer $\ell$, the cached KV context $\mathcal B_b^\ell=(K_b^\ell,V_b^\ell)$ concatenates reference, retrieved, and recent keys and values:
\begin{equation}
 \begin{aligned}
 K_b^\ell
 &=\bigl[K_{\mathrm{ref},b}^\ell;\,
          K_{\mathrm{past},b}^\ell;\,
          K_{\mathrm{last},b}^\ell\bigr],\\
 V_b^\ell
 &=\bigl[V_{\mathrm{ref},b}^\ell;\,
          V_{\mathrm{past},b}^\ell;\,
          V_{\mathrm{last},b}^\ell\bigr].
 \end{aligned}
 \label{eq:historical_bank}
\end{equation}

Semicolons denote concatenation along the token dimension. The retrieved-frame budget $r$ stays fixed as generation continues. We set $r=5$ and generate three latent frames per autoregressive block.

\paragraph{TTT memory.}
We adopt TTT~\cite{sun2024ttt,dalal2025tttvideo} as a fixed-size memory. Each head stores the fast weights $\Theta$ of a two-layer MLP $f_\Theta$ with dimensions $d\!\rightarrow\!4d\!\rightarrow\!d$, initialized from learned weights at the start of a sequence. Their values evolve as generation proceeds, while their dimensions remain fixed. For a latent frame with $N$ tokens, memory projections $(q_i,k_i,v_i)$ define the forward TTT predictor's update and query response:
\begin{equation}
 \begin{aligned}
 \Theta^{+}
 &=\Theta-\frac{1}{N}\sum_{i=1}^{N}
   \eta_i\nabla_{\Theta}\ell_i(\Theta),\\
 u_i&=f_{\Theta^{+}}(q_i).
 \end{aligned}
 \label{eq:ttt_update_read}
\end{equation}
Here $\ell_i$ compares the normalized prediction $f_\Theta(k_i)$ with the normalized residual target $v_i-k_i$. The learned positive rates $\eta_i$ depend on each token, and $u_i$ denotes the raw forward predictor response.

Once a block is complete, we encode it at zero noise and update the persistent TTT state with its clean features in a single chronological pass over latent frames.

\paragraph{Memory integration.}
We place the TTT memory readout beside historical attention in every generator layer. For incoming features $H_b^\ell$, let $A_b^\ell$ denote attention to $\mathcal B_b^\ell$ and the current block, and let $M_b^\ell$ denote the TTT branch response. The memory module contributes
\begin{equation}
 \Delta H_b^\ell
 =\mathcal P_{\rm attn}^{\ell}(A_b^\ell)
  +\mathcal P_{\rm ttt}^{\ell}(M_b^\ell),
 \qquad \ell=1,\ldots,L,
 \label{eq:fusion}
\end{equation}
where $\mathcal P$ denotes the output projections and, for TTT, gates. Both branches independently project the same incoming features and run in parallel. Their combined contribution enters the residual update before subsequent layers form new queries.

\subsection{Training Data and Procedure}
\paragraph{Training data construction.}
For V2V training, we supplement ReCam~\cite{bai2025recammaster} with additional multi-view videos that we render in Unreal Engine (UE) following its construction procedure. Clips from the training splits of DL3DV~\cite{ling2024dl3dv} and RealEstate10K~\cite{zhou2018stereo} are used for I2V training. We construct revisit sequences from selected clips through temporal reversal and repetition, synchronously reordering RGB, depth, intrinsics, and poses. We pair videos generated by MiniMax H3~\cite{minimax2026h3} and Seedance~\cite{bytedance2026seedmodels} with target camera trajectories to supplement visual content and camera-motion diversity. Teacher-generated target videos provide supervision during AR initialization.

\paragraph{Progressive training.}
We first train a bidirectional conditional teacher with flow matching on target videos. Then we initialize the memory-augmented autoregressive generator from this teacher and train it block by block with flow matching. For each block, we use training-video history as context. The current target block is corrupted with noise and supervised by the flow-matching target.

\begin{samepage}
Finally, joint distribution matching distillation (JDMD)~\cite{inspatio2026world} distills the generator to four denoising steps per block using self-generated rollouts. Conditional and text-only streams share the generator, with stream-specific frozen real-score teachers and learned fake-score models for the target and generated distributions, respectively. Their score discrepancy yields an estimated distribution-matching gradient. During blockwise replay, gradients pass through the preceding completed block's clean write and the current adaptation and readout.
\par
\end{samepage}

Training uses eight NVIDIA L20X GPUs (one node) for the 1.3B model and 24 NVIDIA L20X GPUs (three nodes) for the 14B model, with 10,000/2,500 and 4,000/700 AR initialization/DMD iterations, respectively. For inference, eight NVIDIA L20X GPUs jointly process a single video at $832\times480$. Generating a 501-frame sequence takes 11.491~s and 27.839~s for the 1.3B and 14B models, respectively, corresponding to 43.60 and 18.00 FPS. These measurements include GPU input transfer, point-cloud rendering, input TAE encoding and conditioning, generation with full TTT and history retrieval, and output TAE decoding. We precomputed text embeddings and source depth maps; model loading, compilation and warmup, and file I/O are excluded. %

\section{Experiments}
\subsection{Experimental Setup}
\label{sec:experimental_setup}
\paragraph{Benchmark.}
We construct a scene-revisit benchmark with 100 fixed scenes from the RealEstate10K~\cite{zhou2018stereo} test split and three target camera trajectories per scene, yielding 300 test cases.
The \emph{$540^\circ$ rotation revisit} rotates the camera through one and a half turns, revisiting earlier viewing directions after a complete rotation; each sequence contains 237 RGB frames.
The \emph{left--right revisit} turns the camera left, then right, and then left again to revisit previously observed viewing directions; each sequence contains 270 RGB frames.
The \emph{original-path revisit} follows the original recorded camera trajectory, retraces it to the starting pose, and then follows it once more in the original order.
For an original sequence of $N$ frames, this produces $3N-2$ frames without duplicating endpoints at direction changes, giving 604--835 RGB frames per sequence. For each test case, all methods receive the same initial image, text description, target trajectory, and depth estimated solely from that image.

\paragraph{Evaluation metrics.}
We evaluate revisit consistency on generated frame pairs with matched target camera extrinsics. MEt3R~\cite{asim2025met3r} compares visual features in overlapping regions aligned using estimated 3D correspondences. PSNR, LPIPS~\cite{zhang2018lpips}, and SSIM~\cite{wang2004ssim} measure pixel-level, perceptual, and structural agreement in these pairs, respectively. Camera following is measured with VGGT-Omega~\cite{wang2026vggtomega}, using first-frame alignment and reference-depth scale calibration. Rotation error is measured in degrees; translation error is normalized by the median depth of the uncropped first reference frame. For the main comparison, each video uses a fixed crop corresponding to the frozen common input region of the ten baselines. We average measurements within each video, weight videos equally within each trajectory, and average the three trajectories equally.

\paragraph{Baselines.}
The ten baselines span temporal-context and KV-cache mechanisms
(EchoWM~\cite{zhang2026echowm} and LingBot-World 2.0~\cite{gao2026lingbotworld2});
historical-view retrieval and context reconstruction
(DreamX-World~\cite{team2026dreamxworld} and HY-WorldPlay~\cite{sun2025worldplay});
geometry-backed spatial memory
(Alaya-EVOKE (Turbo)~\cite{yin2026evoke}, Lyra 2.0~\cite{shen2026lyra2},
Matrix-Game 3.5~\cite{qian2026matrixgame35}, and Spatia~\cite{zhao2026spatia});
compressed latent memory
(Infinite-World~\cite{wu2026infinite});
and hybrid linear/softmax attention
(SANA-WM (streaming)~\cite{zhu2026sana}).

\subsection{Comparison with Baselines}
\label{sec:baseline_comparison}

\begin{table*}[!tp]
\centering
\vspace{-1em}
\caption{\textbf{Quantitative comparison with baselines.}
To align with the scale of the 14B baselines, Ours uses Wan2.1-14B as its backbone.
The ten baselines and Ours use the same frozen common image region. Rot./Trans. denote rotation error in degrees and normalized translation error.
Arrows indicate preferred directions; bold marks the best value in each column.}

\label{tab:baseline_comparison}
\small
\setlength{\tabcolsep}{6pt}
\resizebox{0.6\linewidth}{!}{%
\begin{tabular}{lrrrrrr}
\toprule
& \multicolumn{4}{c}{Revisit consistency} & \multicolumn{2}{c}{Camera error} \\
\cmidrule(lr){2-5}\cmidrule(lr){6-7}
Method & MEt3R $\downarrow$ & PSNR (dB) $\uparrow$ & LPIPS $\downarrow$ & SSIM $\uparrow$ & Rot. ($^\circ$) $\downarrow$ & Trans. $\downarrow$ \\
\midrule
DreamX-World~\cite{team2026dreamxworld} & 0.4572 & 11.9905 & 0.6215 & 0.3927 & 46.7494 & 0.3223 \\
Alaya-EVOKE (Turbo)~\cite{yin2026evoke} & 0.2285 & 14.6946 & 0.4287 & 0.4707 & 14.1774 & 0.2518 \\
HY-WorldPlay~\cite{sun2025worldplay} & 0.2700 & 13.3298 & 0.5513 & 0.4731 & 43.9574 & 0.2565 \\
Infinite-World~\cite{wu2026infinite} & 0.3810 & 12.0287 & 0.6254 & 0.3909 & 40.5170 & 0.2320 \\
EchoWM~\cite{zhang2026echowm} & 0.3921 & 13.2527 & 0.5720 & 0.4455 & 34.2408 & 0.4058 \\
LingBot-World 2.0~\cite{gao2026lingbotworld2} & 0.4550 & 10.8367 & 0.6560 & 0.3452 & 29.1937 & 0.4106 \\
Lyra 2.0~\cite{shen2026lyra2} & 0.1930 & 16.5464 & 0.3793 & 0.5590 & 17.6767 & 0.1421 \\
Matrix-Game 3.5~\cite{qian2026matrixgame35} & 0.3226 & 15.2924 & 0.4653 & 0.5154 & \textbf{5.9979} & 0.5044 \\
SANA-WM (streaming)~\cite{zhu2026sana} & 0.4176 & 13.4809 & 0.5572 & 0.4038 & 20.4114 & 0.2939 \\
Spatia~\cite{zhao2026spatia} & 0.1568 & 16.1835 & 0.3165 & 0.6227 & 23.8835 & 0.2864 \\
\midrule
Ours & \textbf{0.0974} & \textbf{20.5188} & \textbf{0.2087} & \textbf{0.7207} & 10.4581 & \textbf{0.0746} \\
\bottomrule
\end{tabular}%
}
% \vspace{-1em}
\end{table*}

\begin{figure*}[!t]
\centering
% \vspace{-1mm}
\includegraphics[width=\textwidth]{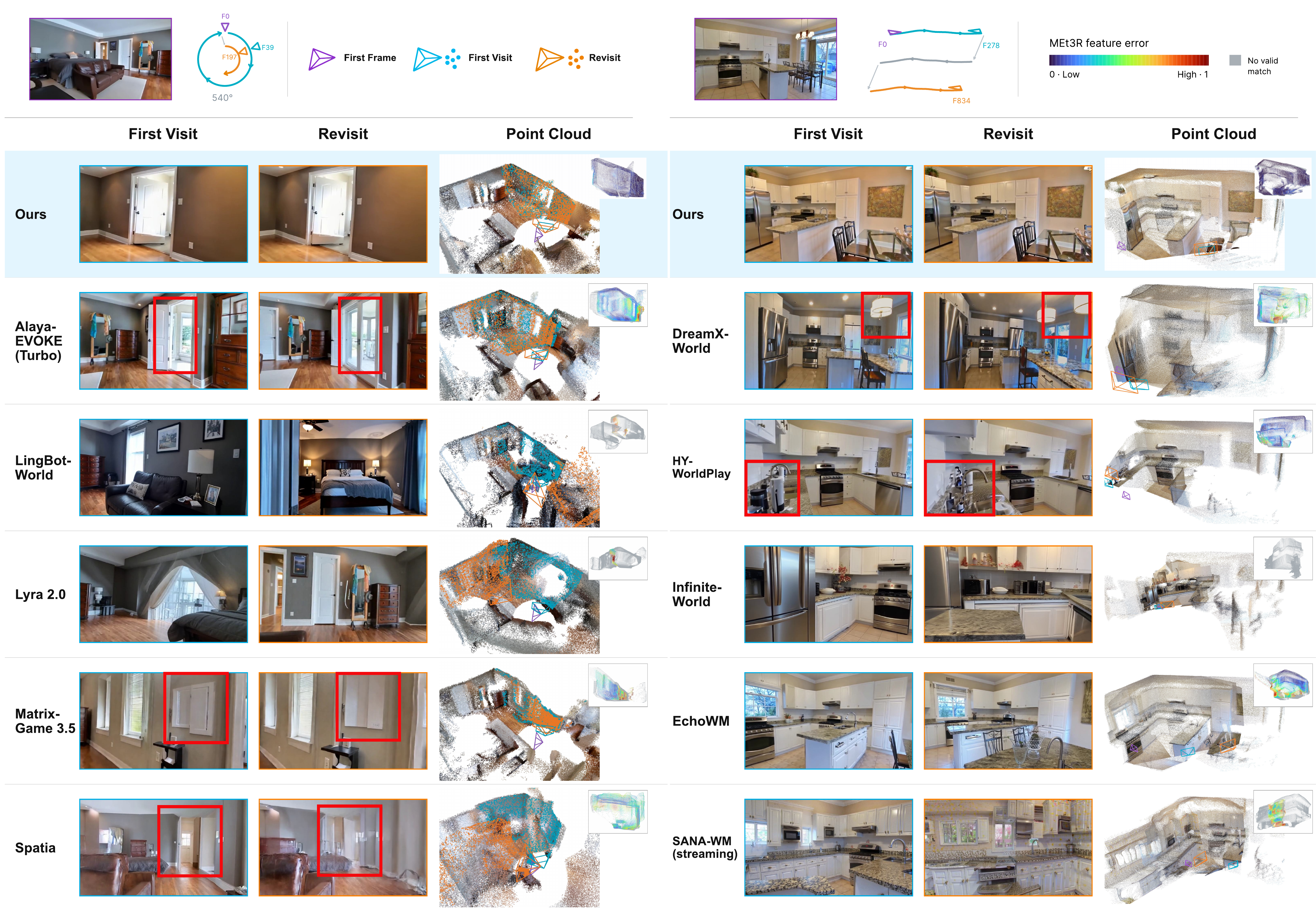}
\caption{\textbf{Qualitative comparison with baselines.}
The figure shows how each method preserves previously generated scenes after the camera moves away and returns.
The left group shows the $540^\circ$ rotation revisit, and the right group shows the original-path revisit.
The top shows the initial frames and schematic target camera trajectories.
Within each group, each row corresponds to one method and shows, from left to right, the generated frame at the first visit, the generated frame at the revisit, and the corresponding point-cloud visualization.
The upper-right inset of each point-cloud panel shows a point-cloud visualization of the MEt3R feature error for the corresponding first-visit/revisit frame pair.
Purple, cyan, and orange denote the initial frame, first visit, and revisit, respectively.
In the left group, selected point-cloud visualizations additionally use cyan and orange annotations to distinguish the first-visit and revisit views. These annotations are omitted in the right group because the two reconstructions overlap well.
All error insets use the same color scale, with colors progressing from purple to red as feature dissimilarity increases; gray denotes regions without valid correspondences.}
\label{fig:baseline_revisit_comparison}
\vspace{-2mm}
\end{figure*}

\paragraph{Quantitative Results.}
We use our 14B model for the main-paper quantitative and qualitative comparisons with external baselines.
Table~\ref{tab:baseline_comparison} compares our method with ten existing systems using the same target camera trajectories and a common evaluation region.
Our method achieves the best aggregate results on all four revisit metrics, indicating stronger preservation of previously generated scene content in terms of pixel fidelity, perceptual similarity, structural similarity, and multi-view consistency.

\paragraph{Qualitative Results.}
Figure~\ref{fig:baseline_revisit_comparison} shows results for the $540^\circ$ rotation revisit and the original-path revisit.
Some baselines fail to preserve previously generated scene content when revisiting after large-angle rotations, producing substantially different views with the two visits visibly misaligned in the reconstructions.
Other methods return to similar scene views, but local structures and appearance details still change after extended exploration; the corresponding MEt3R feature-error visualizations further reveal inconsistencies in regions with valid correspondences.
Our method preserves both the overall layout and local details in the revisits shown.

\subsection{Ablation}
\label{sec:memory_ablation}
\begin{table}[!tp]
\centering
\vspace{-1em}
\caption{\textbf{Ablation of memory design.}
All ablation experiments use a Wan2.1-1.3B backbone. Arrows indicate preferred directions; bold marks the best value in each column.}

\label{tab:memory_ablation}
\small
\setlength{\tabcolsep}{6pt}
\resizebox{\linewidth}{!}{%
\begin{tabular}{lrrrrrr}
\toprule
& \multicolumn{4}{c}{Revisit consistency} & \multicolumn{2}{c}{Camera error} \\
\cmidrule(lr){2-5}\cmidrule(lr){6-7}
Method & MEt3R $\downarrow$ & PSNR (dB) $\uparrow$ & LPIPS $\downarrow$ & SSIM $\uparrow$ & Rot. ($^\circ$) $\downarrow$ & Trans. $\downarrow$ \\
\midrule
Sliding Window & 0.3478 & 14.1046 & 0.4855 & 0.4909 & 15.4914 & 0.1776 \\
Retrieval Only & 0.2797 & 15.1050 & 0.4205 & 0.4419 & 9.8192 & 0.1456 \\
TTT Only & 0.3051 & 15.7892 & 0.4409 & 0.5908 & 13.2400 & 0.1280 \\
\midrule
Layerwise Hybrid TTT & 0.1427 & 18.6494 & 0.2791 & 0.6637 & 9.1722 & 0.0773 \\
GDN & 0.1277 & 19.1538 & 0.2557 & 0.6777 & 11.4459 & 0.1015 \\
\midrule
Ours (TTT RESET) & 0.1947 & 17.5435 & 0.3455 & 0.5766 & \textbf{7.0583} & 0.0980 \\
Ours & \textbf{0.1074} & \textbf{20.0546} & \textbf{0.2214} & \textbf{0.6986} & 10.7943 & \textbf{0.0696} \\
\bottomrule
\end{tabular}%
}
\vspace{-1em}
\end{table}

\begin{figure}[!tp]
\centering
\includegraphics[width=\linewidth]{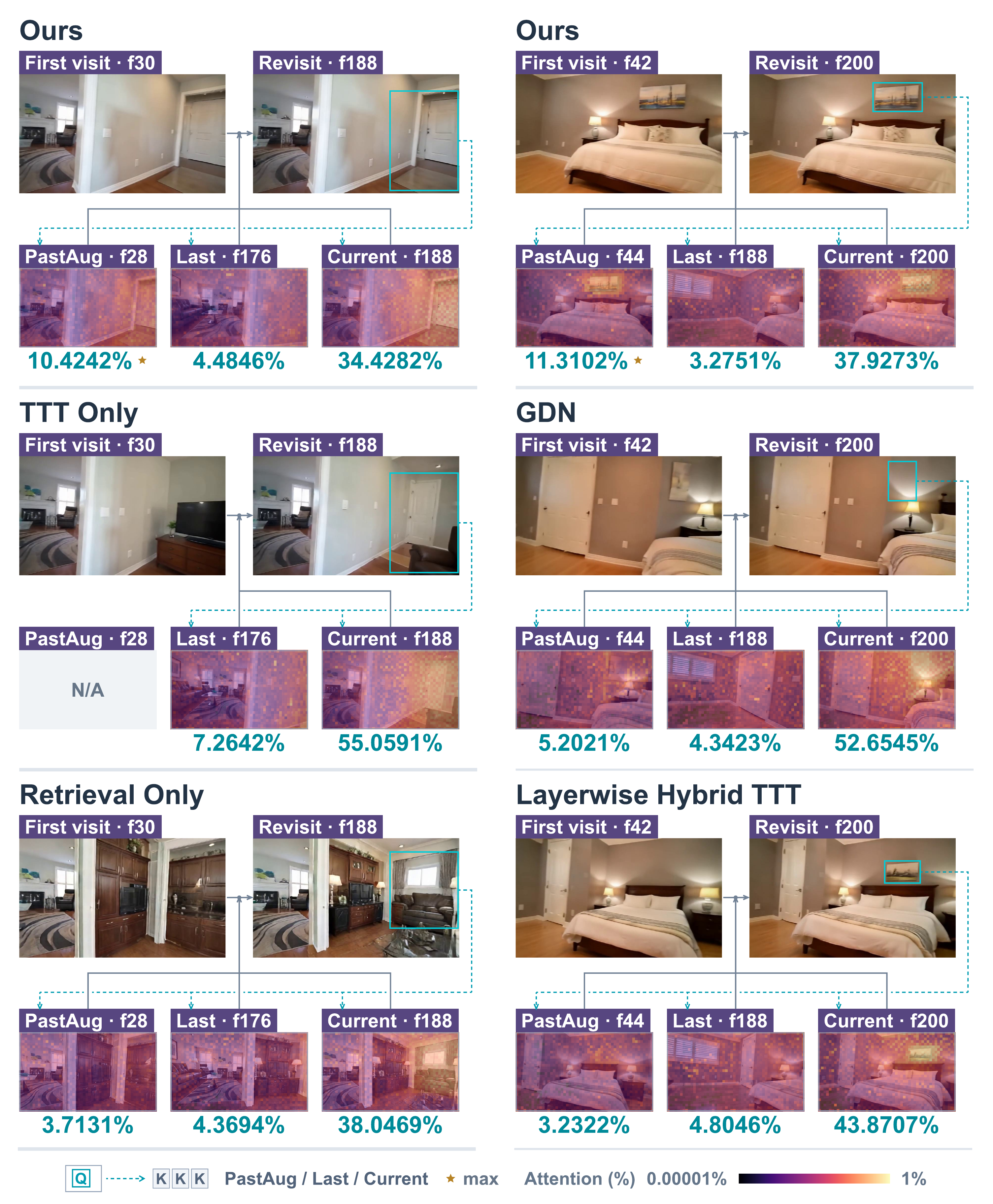}
\caption{\textbf{Scene memory configurations.}
\vspace{-1mm}
The left column compares Ours, TTT Only, and Retrieval Only; the right compares Ours, GDN, and Layerwise Hybrid TTT.
Top panels show each method's own first visit and revisit.
\textbf{Left:} Ours preserves its doorway layout, whereas the single-route variants alter established content.
\textbf{Right:} Ours retains its headboard picture, while GDN loses its side-wall picture. Layerwise Hybrid TTT shows a blank headboard wall at frame 42 but a picture at frame 200. All maps use the 16th layer. The cyan box marks the query region (Q) in the revisit frame. The percentage below each heatmap indicates the average fraction of attention that queries in this region allocate to the displayed frame. The heatmap further shows how this attention is spatially distributed within that frame, with each position colored by the average attention it receives. Stars mark the highest PastAug single-frame attention percentage across methods within each case; N/A indicates that no corresponding retrieval keys are available.}
\label{fig:persistent_state}
\label{fig:memory_layout}
\vspace{-1mm}
\end{figure}

\paragraph{Quantitative Results.}
Table~\ref{tab:memory_ablation} compares memory configurations and state-persistence settings. The complete model achieves the best results on all four aggregate revisit metrics among these configurations, indicating stronger preservation of previously generated scene content.

\subsubsection{Analysis of Scene Memory}

\paragraph{Memory configurations.}
Sliding Window uses recent context without either long-term memory route; TTT Only and Retrieval Only retain one route each, while Ours combines both (Table~\ref{tab:memory_ablation}). Figure~\ref{fig:persistent_state} (left) compares each method with its own generated history. Ours preserves the doorway arrangement, whereas TTT Only replaces its television and cabinet with a door and chair. Retrieval Only replaces the cabinets and counter beside its television with a window and sofa, although the displayed retrieved observation still contains the earlier cabinets. This illustrates our method helps the current representation use retrieved observations more effectively. To further examine this behavior, we visualize attention maps for the displayed query regions. Compared with Ours, Retrieval Only assigns less attention to the shown PastAug frame and slightly more to the Current frame. This attention pattern provides further support for our method's more effective use of retrieved observations.

We further examine the linear-attention memory unit (TTT versus GDN) and how linear-attention memory and historical attention are organized across layers. GDN~\cite{yang2024gated} replaces TTT with a gated delta state while retaining retrieval-augmented attention at every layer. Motivated by hybrid architectures~\cite{dao2024transformers,zhu2026sana}, Layerwise Hybrid TTT interleaves TTT-equipped layers with layers that use retrieval-augmented attention without TTT. In Fig.~\ref{fig:memory_layout} (right), Ours retains its headboard picture and GDN loses its side-wall picture; Layerwise Hybrid TTT shows a blank headboard wall on the first visit and a picture on revisit. The quantitative and qualitative comparisons favor TTT over GDN for preserving revisited scene content and support combining both memory readouts at every layer. The joint contribution lets subsequent layers form queries from features informed by both routes.

\begin{figure}[!t]
\centering
\includegraphics[width=0.6\linewidth]{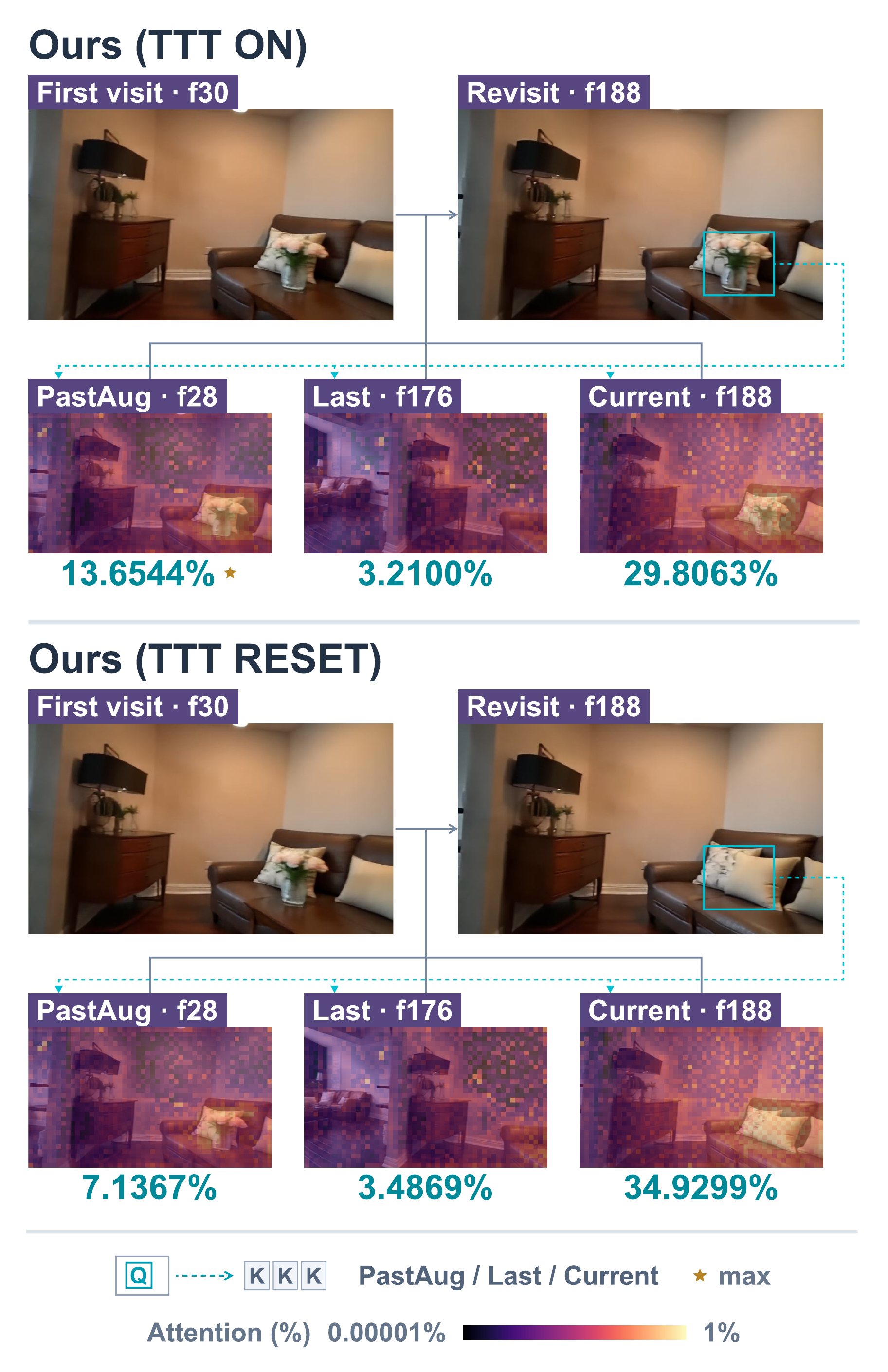}
\vspace{-1mm}
\caption{\textbf{Persistence of TTT state.}
ON retains the bouquet and glass vase seen on the first visit; both disappear under RESET on revisit. The top panels show the first visit (frame 30) and revisit (frame 188). Cyan boxes select the bouquet-and-vase region; heatmaps from the 16th layer show attention to PastAug F28, Last F176, and Current F188, using the readout definitions in Fig.~\ref{fig:persistent_state}.}
\label{fig:state_reset}
\vspace{-1mm}
\end{figure}

\paragraph{Persistence of TTT state.}
Ours and RESET share a generated prefix before the revisit; RESET restores the TTT fast weights to their learned initialization before each subsequent block, while retaining within-block TTT computation, historical retrieval, and local convolution context. Unlike Retrieval Only, which is trained separately without the TTT branch, RESET uses the same trained generator as Ours. In Fig.~\ref{fig:state_reset}, Ours retains the bouquet and glass vase seen on the first visit, whereas both disappear under RESET during the revisit, even though they remain visible in the displayed retrieved frame. This contrast supports carrying accumulated scene context across blocks in a fixed-size TTT state to stabilize revisited content.

\begin{figure}[!t]
\centering
\vspace{-1mm}
\includegraphics[width=\linewidth]{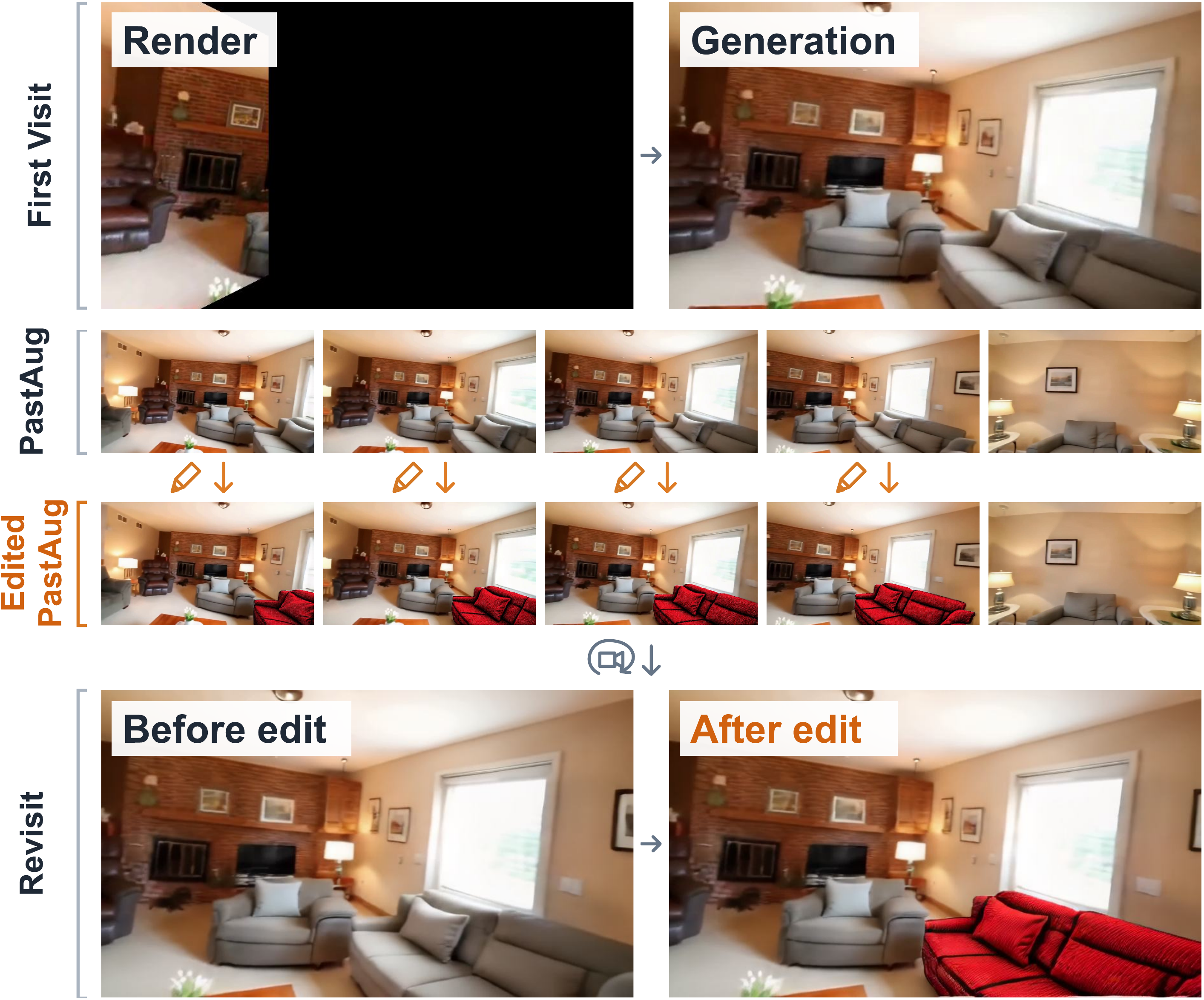}
\caption{\textbf{Local Editability with Persistent Scene Memory.}
First Visit shows the render and generated view; black render regions lack projected source content.
PastAug and Edited PastAug show the five retrieved inputs used for the displayed revisit block.
Only the foreground sofa is given a red comic appearance in historical regions without render coverage.
Revisit compares paired outputs at frame 188 using original (Before edit) or edited (After edit) PastAug. The sofa adopts the edited appearance while the overall room layout remains recognizable.}
\label{fig:history_appearance}
\vspace{-2mm}
\end{figure}

\paragraph{Local Editability with Persistent Scene Memory.}
We examine whether the model retains the overall scene layout when retrieved appearance changes (Fig.~\ref{fig:history_appearance}). We stylize only the foreground sofa in historical images, restricting edits to regions without render coverage and leaving pixels outside the object unchanged. Starting from the same saved runtime state, including the accumulated TTT memory, we generate paired continuations with original or edited PastAug under matched camera conditions and sampling noise. The sofa adopts the edited appearance, while the room layout and arrangement of its principal furnishings remain recognizable. This behavior is consistent with persistent TTT state helping preserve the overall scene layout.

\subsection{Application}
\label{sec:shared_scene_application}
\begin{figure}[!t]
\centering
\vspace{-1mm}
\includegraphics[width=\linewidth]{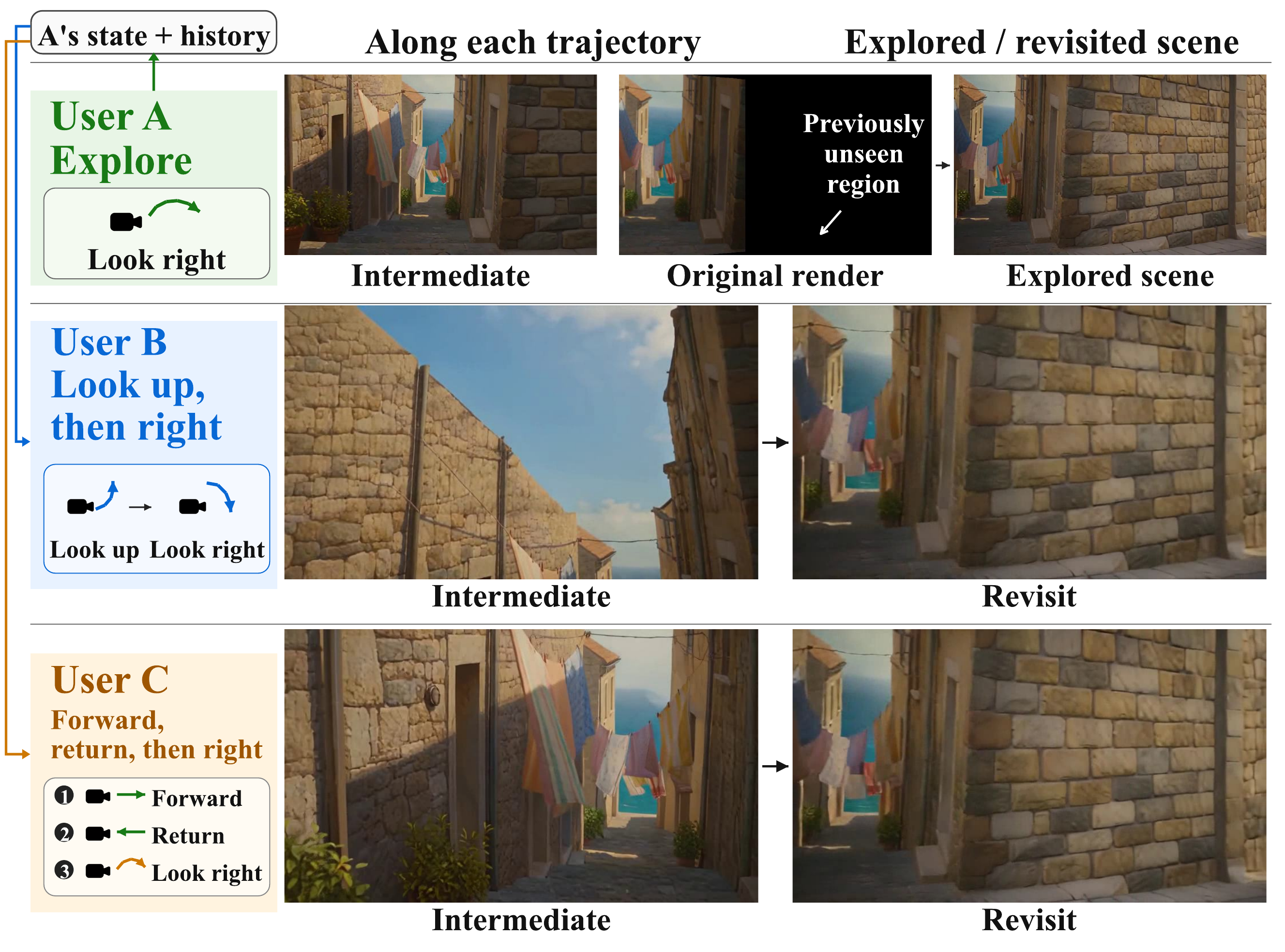}
\caption{\textbf{Different users, a shared scene.}
During exploration A (green), TTT-Scene generates a masonry wall where the \emph{Original render} lacks geometry coverage.
After A returns to its starting viewpoint, its final TTT state and generated frames are saved as common initial memory (top box).
Independent branches B (blue) and C (orange) reuse this memory: B looks up before turning right; C moves forward and returns before turning right.
At matched target camera poses and source-video times, both revisit A's generated wall, preserving its masonry appearance and the surrounding alley layout, demonstrating that TTT-Scene's scene memory can be saved and reused across independent explorations.}
\label{fig:shared_scene_application}
\vspace{-2mm}
\end{figure}

\subsubsection{Different Users, a Shared Scene}
Beyond single-trajectory revisits, TTT-Scene supports memory reuse across independent explorations (Fig.~\ref{fig:shared_scene_application}). We save the persistent TTT state and generated frames from exploration A to initialize branches B and C, which independently update their states and retrieve history under the same fixed frame budget. Despite following different camera paths, both branches preserve the previously generated wall and surrounding layout, demonstrating reuse of an established scene across explorations.

\begin{figure}[!t]
\centering
\vspace{-1mm}
\includegraphics[width=\linewidth]{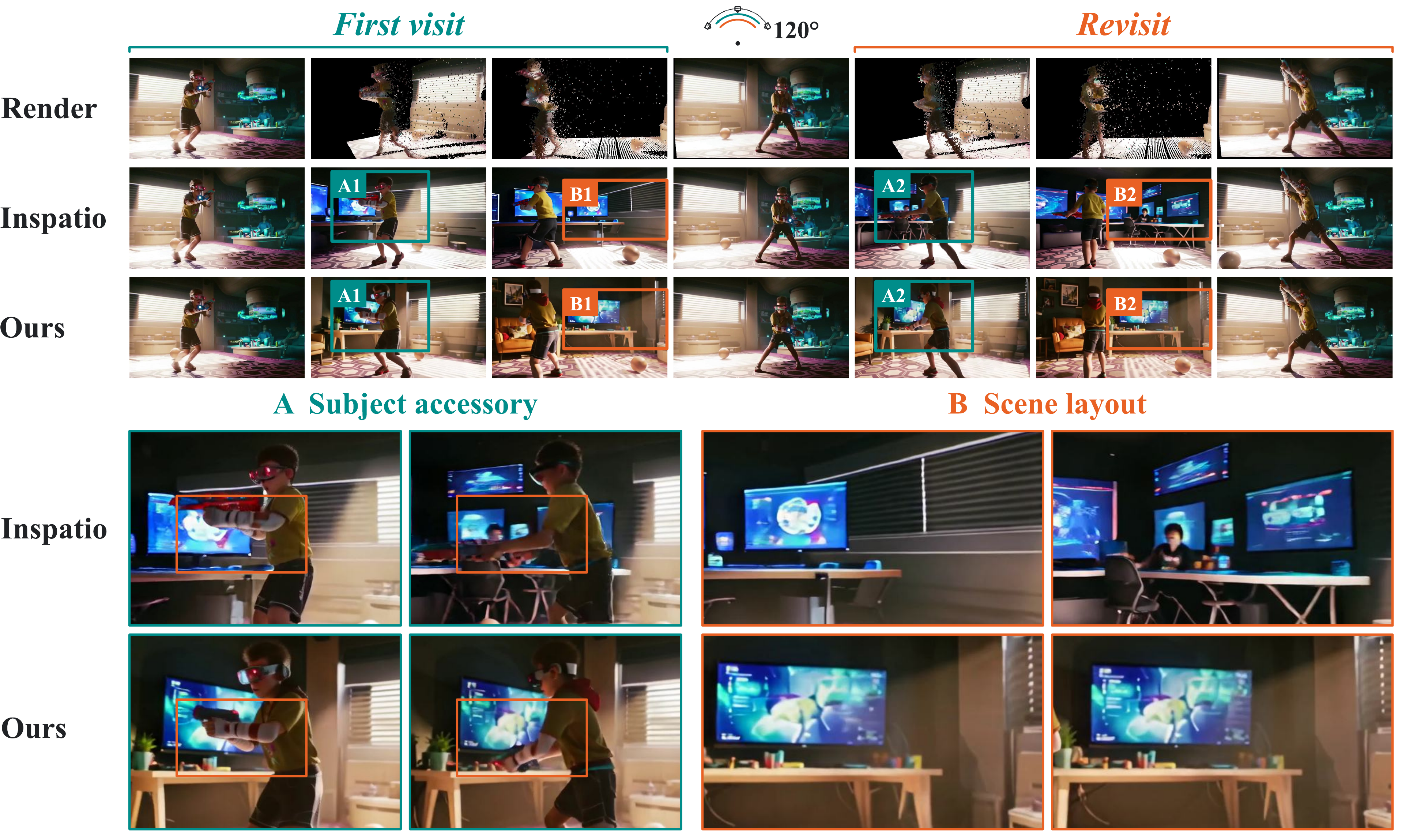}
\caption{\textbf{Subject and background consistency during dynamic scene exploration.}
Panel A highlights subject details: the white forearm guards visible on the first visit are not preserved by Inspatio on revisit, whereas ours retains them.
Panel B highlights the background: Inspatio changes the screen and furniture arrangement and introduces an additional person, while ours preserves the previously generated layout.}
\label{fig:dynamic_scene_consistency}
\vspace{-2mm}
\end{figure}

\subsubsection{Subject and Background Consistency in Dynamic Scenes}
The public inference interfaces examined for our main baselines do not provide time-aligned novel-view generation conditioned on a complete dynamic reference video. We therefore compare with Inspatio~\cite{inspatio2026world}, which supports this setting through streaming generation with sliding-window history. Both methods use the same reference video and target camera trajectory. During camera revisits, Inspatio loses previously visible subject accessories and changes the generated background arrangement. In the illustrated example (Fig.~\ref{fig:dynamic_scene_consistency}), TTT-Scene preserves these subject details and the previously established background layout as the subject continues moving.

\section{Conclusion}
We presented TTT-Scene, a persistent scene memory method for real-time interactive exploration of static and dynamic scenes. By combining fixed-size TTT states with retrieval-based history attention at every generator layer, TTT-Scene preserves generated scene content through accumulated memory and direct access to historical observations under a fixed reading budget. This design supports subject and scene consistency during exploration and revisits, while four-step distillation enables real-time generation conditioned on reference images or videos. Beyond a single exploration session, saved TTT states and generated frames can be reused for later revisits or shared with other users, allowing independent exploration of the same scene along different camera paths. 

\section*{LLM Usage Statement}
The authors used ChatGPT (OpenAI) to assist in editing and refining author-produced text, related-work discussions, and citation formatting; refining code and implementation; and refining experimental designs, analyses, visual materials, and the presentation of research ideas and conclusions.
These uses supported the refinement of author-developed content.

As described in Section~3.3, MiniMax H3 and Seedance were used to generate synthetic videos to supplement the diversity of visual content and camera motion in the training data.

The authors take full responsibility for all submitted content, including the accuracy of citations, the correctness of the implementation and experimental results, and the validity of the scientific claims, regardless of any LLM or AI-tool use.

\phantomsection
\pdfbookmark[1]{References}{bib}
{\small
\raggedbottom

}
\clearpage
\setcounter{section}{0}
\setcounter{figure}{0}
\setcounter{table}{0}
\setcounter{equation}{0}
\renewcommand{\theHsection}{supp.\arabic{section}}
\renewcommand{\theHfigure}{supp.\arabic{figure}}
\renewcommand{\theHtable}{supp.\arabic{table}}
\renewcommand{\theHequation}{supp.\arabic{equation}}
\renewcommand{\thetable}{S\arabic{table}}
\renewcommand{\thefigure}{S\arabic{figure}}
\renewcommand{\thesection}{S\arabic{section}}
\renewcommand{\theequation}{S\arabic{equation}}
\renewcommand{\dbltopfraction}{0.98}
\renewcommand{\dblfloatpagefraction}{0.95}
\renewcommand{\textfraction}{0.02}
\setcounter{dbltopnumber}{3}
\setlength{\dblfloatsep}{8pt plus 2pt minus 2pt}
\setlength{\dbltextfloatsep}{10pt plus 2pt minus 2pt}
\makeatletter
\setlength{\@dblfptop}{0pt}
\setlength{\@dblfpsep}{14pt}
\setlength{\@dblfpbot}{0pt plus 1fil}
\makeatother
\lefthyphenmin=2
\righthyphenmin=3
\twocolumn[{%
\begin{center}
\pdfbookmark[0]{Supplementary Material}{supplement}
{\Large\bfseries TTT-Scene\enspace---\enspace Supplementary Material\par}
\end{center}
\vspace{1em}
\par\medskip
}]
\raggedbottom
\section{Dynamic-reference Evaluation on OpenVid}
\label{sec:supp_openvid_dynamic}

\begingroup
\setlength{\intextsep}{4pt}
\captionsetup[table]{font=footnotesize,skip=3pt}
% Generated by tmp/scripts/build_supplement_20261118.py.

\begin{table}[!ht]
\centering
\caption{\textbf{Dynamic-reference comparison on OpenVid.}
We use Wan2.1-1.3B to match the model size of Inspatio. Arrows indicate preferred directions; bold marks the best value in each column.}
\label{tab:supp_openvid_overall}
\footnotesize
\setlength{\tabcolsep}{2pt}
\begin{tabular*}{\linewidth}{@{\extracolsep{\fill}}lrrrrrr@{}}
\toprule
Method & \shortstack{MEt3R\\$\downarrow$} & \shortstack{PSNR\\(dB) $\uparrow$} & \shortstack{LPIPS\\$\downarrow$} & \shortstack{SSIM\\$\uparrow$} & \shortstack{Rot.\\($^\circ$) $\downarrow$} & \shortstack{Trans.\\$\downarrow$} \\
\midrule
Inspatio & 0.1595 & 19.3842 & 0.2181 & 0.6519 & 22.3191 & 0.2166 \\
Ours & \textbf{0.0803} & \textbf{21.1812} & \textbf{0.1427} & \textbf{0.7227} & \textbf{15.5401} & \textbf{0.0603} \\
\bottomrule
\end{tabular*}
\end{table}

\endgroup

% \paragraph{Protocol.}
We evaluate 40 OpenVid~\cite{nan2025openvid} scenes with three camera trajectory types, yielding 120 videos per method. The \emph{$540^\circ$ rotation revisit} rotates the camera through one and a half turns, revisiting earlier viewing directions after a complete rotation. The \emph{left--right revisit} turns the camera left, then right, and then left again. The \emph{designed-trajectory revisit} applies the main paper's original-path revisit procedure to a set of designed complex camera trajectories: each trajectory is traversed forward, retraced to its starting pose, and traversed forward again. As in the main-paper ablation, we use Wan2.1-1.3B as our backbone and compare with Inspatio 1.3B~\cite{inspatio2026world}. Both methods receive the same 81-frame dynamic reference video, source-frame indices, and target camera poses. TTT-Scene outperforms Inspatio on all six aggregate metrics in Table~\ref{tab:supp_openvid_overall}, with better revisit consistency and camera following in dynamic scenes.

\section{Live Interactive Demo}
\label{sec:supp_live_demo}
We implement TTT-Scene as an interactive demo that allows users to control the camera during video generation. Users select a scene from the thumbnail panel and use W/S to move forward/backward and A/D to move left/right. The up/down arrow keys tilt the camera up/down, while the left/right arrow keys turn it left/right. Figure~\ref{fig:supp_live_demo} shows the interface.

\section{Additional Local Editing Examples}

We examine whether the model retains the overall scene layout when retrieved appearance changes. Figure~\ref{fig:supp_local_editing} extends the main paper's sofa stylization example to six cases covering local edits such as object insertion and recoloring. Following the main paper, edits are restricted to regions without render coverage, leaving pixels outside the edited regions unchanged. Starting from the same saved runtime state, including the accumulated TTT memory, we generate paired continuations with original or edited PastAug under matched camera conditions and sampling noise. In these examples, the local edits appear in the generated revisits, while the overall scene layout and arrangement of the surrounding objects remain recognizable. This behavior is consistent with persistent TTT state helping preserve the overall scene layout.

\section{Additional Shared-Scene Examples}
\label{sec:supp_shared_scene}
Figure~\ref{fig:supp_shared_scene} provides six additional examples following the main paper's shared-scene setting. We save the persistent TTT state and generated frames from exploration A to initialize branches B and C, which independently update their states and retrieve history under the same fixed frame budget.

Despite following different camera paths, both branches preserve the previously established scene appearance and layout. Views at matched target camera poses and source-video times show this consistency across the three explorations. These examples demonstrate reuse of an established scene across independent explorations.

\section{Additional Dynamic Revisit Examples}

The public inference interfaces examined for our main baselines do not provide time-aligned novel-view generation conditioned on a complete dynamic reference video. Following the main paper, we therefore compare with Inspatio~\cite{inspatio2026world}, which supports this setting through streaming generation with sliding-window history. Both methods use the same reference video and target camera trajectory.

Figure~\ref{fig:supp_dynamic_revisits} extends the main paper's qualitative comparison to six additional examples. In the selected crops, Inspatio shows changes in previously visible subject details, objects, or background arrangements during camera revisits. TTT-Scene preserves these subject details and the previously established background layout as the subjects continue moving.

\section{More I2V and V2V Examples}
Figures~\ref{fig:supp_dynamic_examples} and~\ref{fig:supp_i2v_examples}
show seven video-conditioned dynamic scenes and seven image-conditioned
scenes, respectively. Each example follows a camera path from a first
visit through intermediate views to a revisit, alongside the reference
and rendered conditioning.

\onecolumn
\begingroup
\captionsetup{font=small,skip=3pt}
\setlength{\parskip}{0pt}

\par\noindent\begin{minipage}{\textwidth}
\centering
\captionsetup{type=figure,position=bottom}
\includegraphics[width=\linewidth,height=0.92\textheight,keepaspectratio]{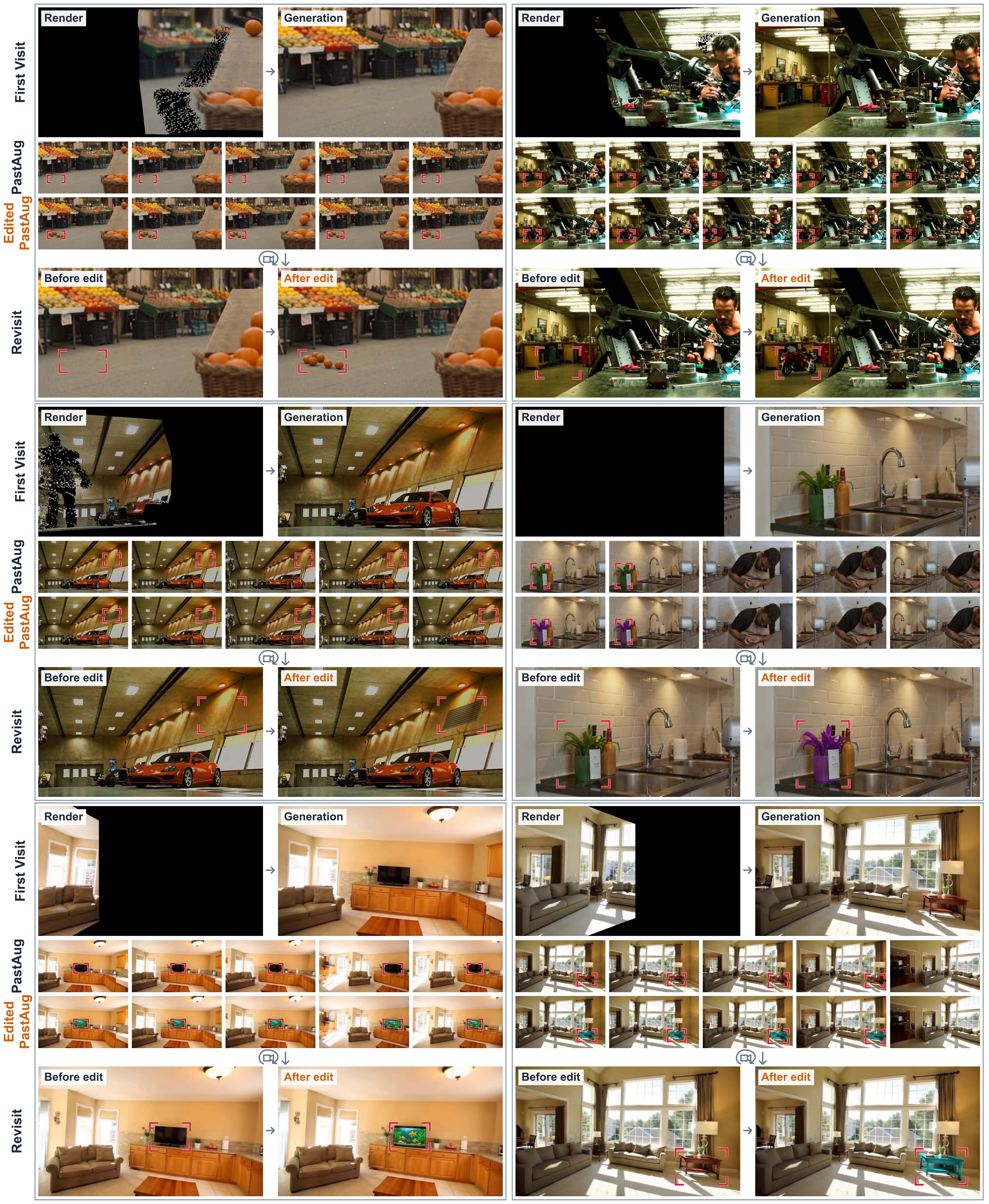}
\caption{\textbf{Additional examples of local editing with persistent scene memory.}
For each example, \emph{First Visit} shows the render and the corresponding
generated view. \emph{PastAug} and \emph{Edited PastAug} show the five retrieved
history frames before and after local editing. \emph{Revisit} compares outputs
generated with the original (\emph{Before edit}) and edited (\emph{After edit})
PastAug. Red brackets mark the regions targeted by the edits.}
\label{fig:supp_local_editing}
\end{minipage}\par

\newpage

\noindent\begin{minipage}{\textwidth}
\centering
\captionsetup{type=figure,position=bottom}
\includegraphics[width=\linewidth,height=0.92\textheight,keepaspectratio]{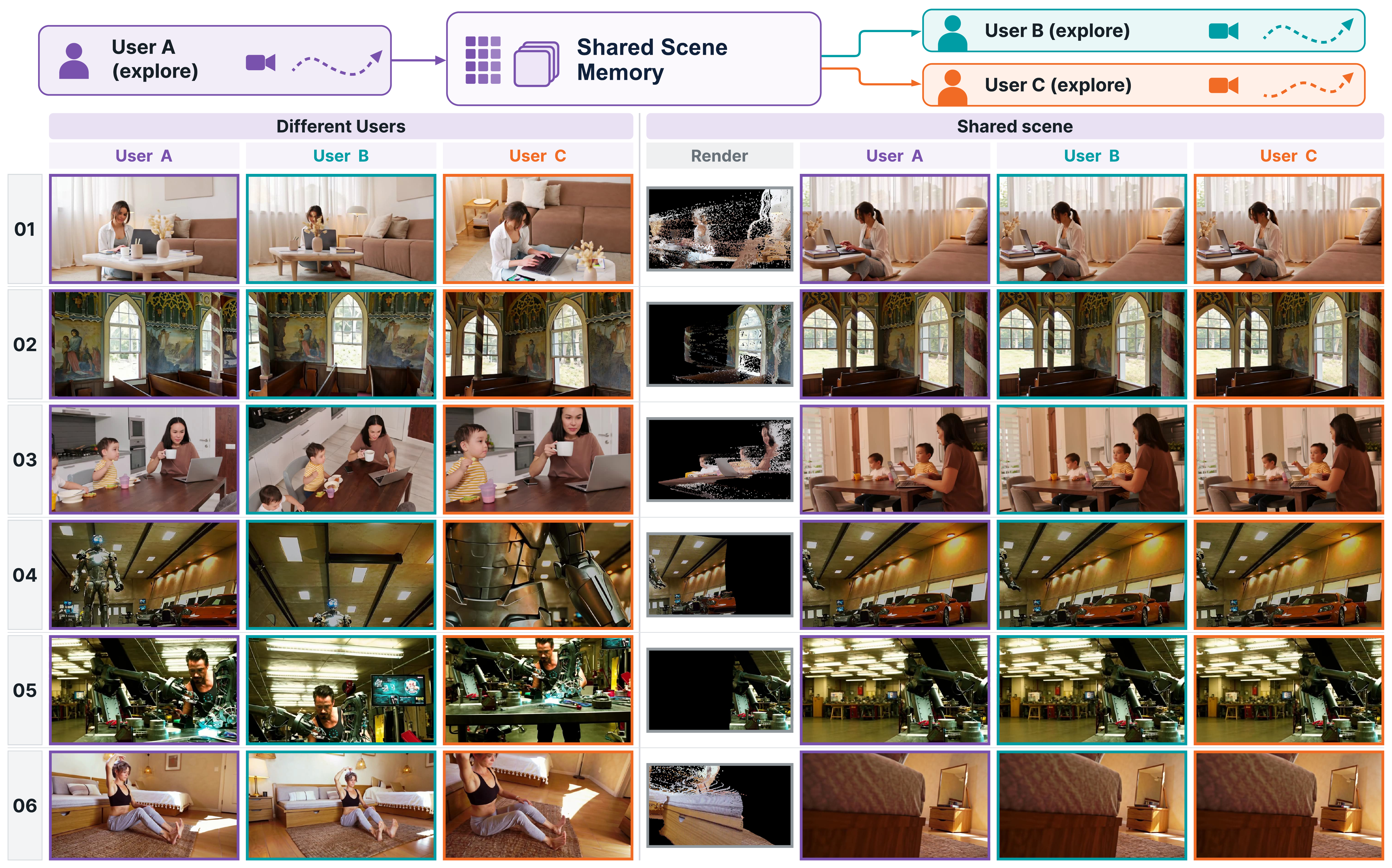}
\caption{\textbf{Additional examples of different users sharing an established scene.}
Top: exploration A produces scene memory comprising the persistent TTT state and generated frames, which is reused to initialize independent explorations B and C. Each row presents one example. Left: views from the three different exploration paths. Right: the reference render and generated views from A, B, and C at matched target camera poses and source-video times, showing consistent scene appearance and layout across explorations.}
\label{fig:supp_shared_scene}
\end{minipage}\par

\vspace{4pt}
\nointerlineskip
\setcounter{figure}{5}
\noindent\begin{minipage}{\textwidth}
\centering
\includegraphics[width=0.72\linewidth]{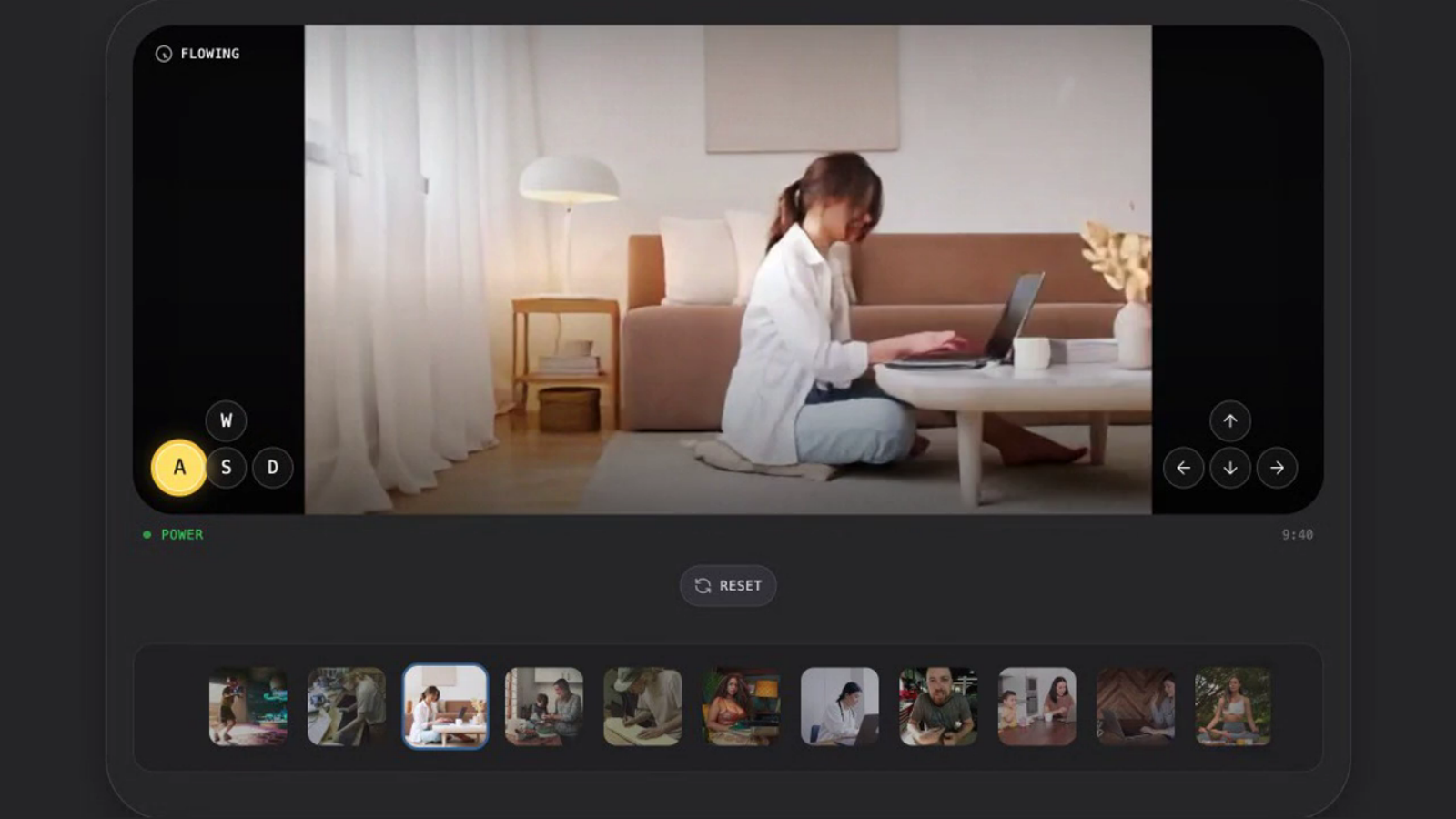}
\captionsetup{type=figure,position=bottom,font=small,skip=3pt}
\caption{\textbf{Live interactive demo.} A screenshot of the interface showing the generated view, keyboard controls, and scene-selection panel. The highlighted A key indicates leftward camera movement.}
\label{fig:supp_live_demo}
\end{minipage}
\par
\setcounter{figure}{2}

\newpage

\noindent\begin{minipage}{\textwidth}
\centering
\captionsetup{type=figure,position=bottom}
\includegraphics[width=\linewidth,height=0.92\textheight,keepaspectratio]{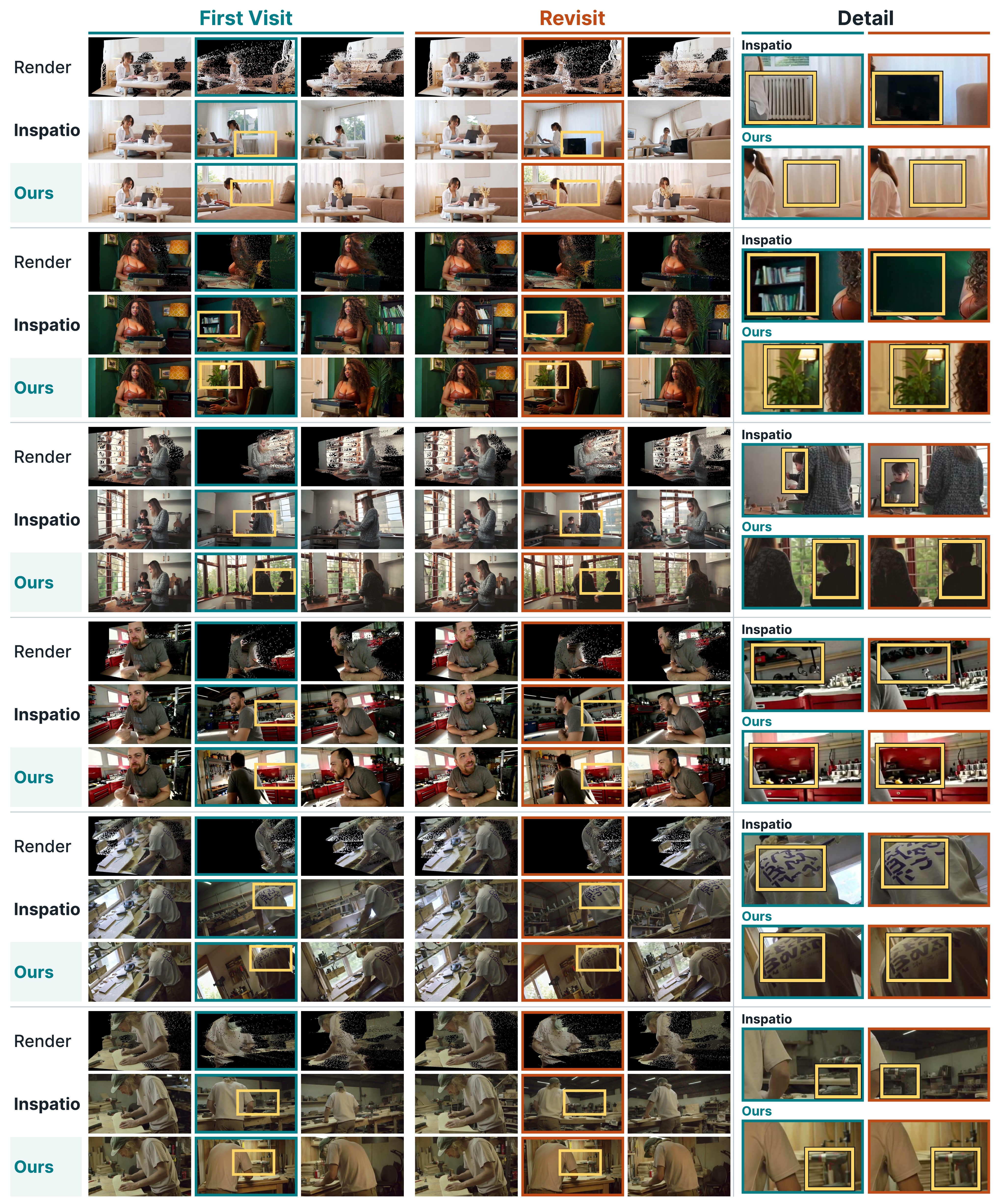}
\caption{\textbf{Additional examples of subject and background consistency in dynamic scenes.}
For each example, we show the rendered conditioning (\emph{Render}) and the
outputs of Inspatio and TTT-Scene (\emph{Ours}) at the first visit and revisit.
The \emph{Detail} panel enlarges the yellow-boxed regions from the selected
frames, with the first visit on the left (cyan) and the revisit on the right (orange).}
\label{fig:supp_dynamic_revisits}
\end{minipage}\par

\newpage

\noindent\begin{minipage}{\textwidth}
\centering
\captionsetup{type=figure,position=bottom}
\includegraphics[width=\linewidth,height=0.92\textheight,keepaspectratio]{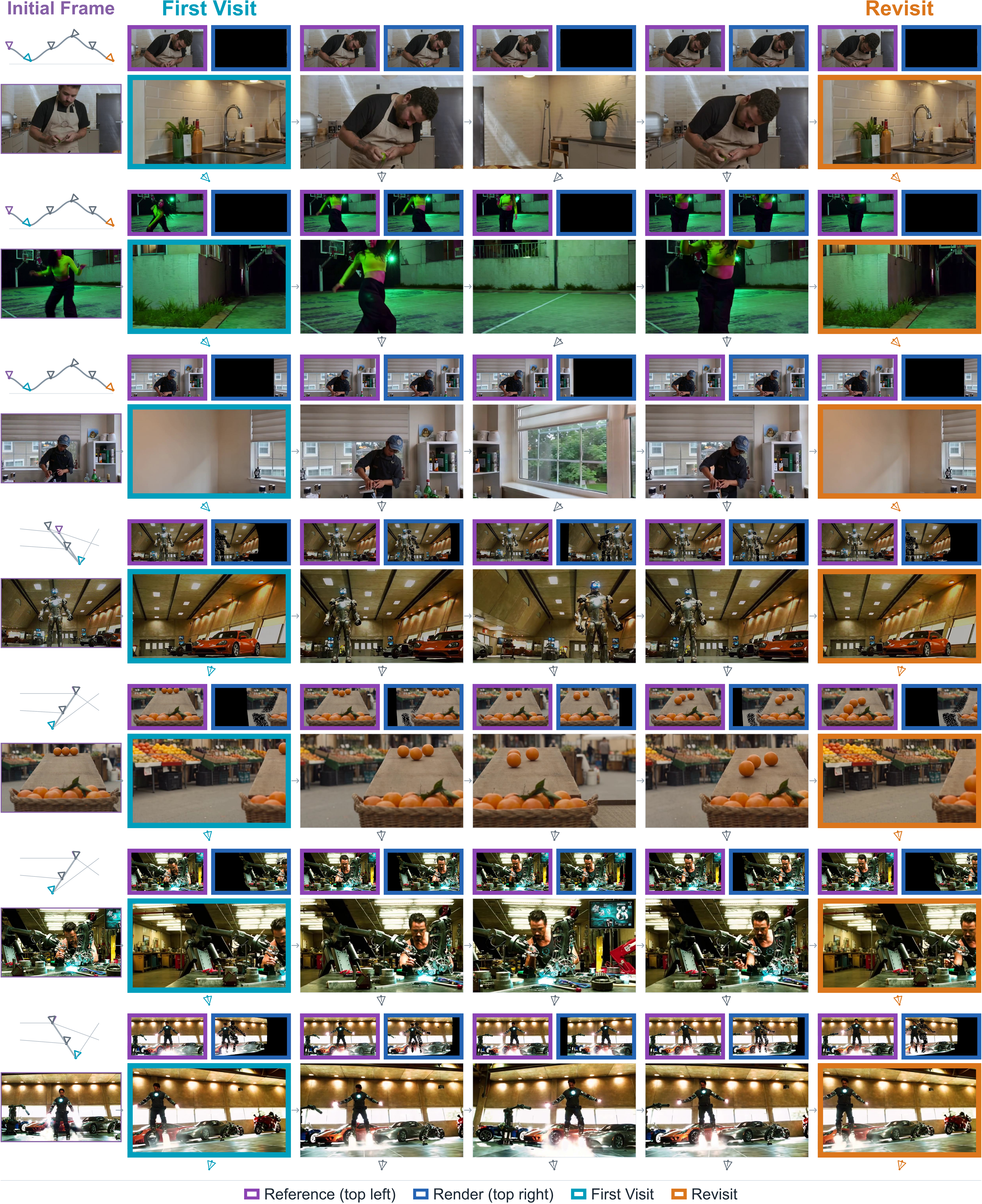}
\caption{\textbf{Additional video-conditioned dynamic scenes.}
The examples cover people, articulated motion, and moving objects.
Ref shows the time-matched input-video frame, and Render shows its warp
to the target view. The generated views show the evolving scene along
the camera path, including the first visit and revisit.}
\label{fig:supp_dynamic_examples}
\end{minipage}\par

\newpage

\noindent\begin{minipage}{\textwidth}
\centering
\captionsetup{type=figure,position=bottom}
\includegraphics[width=\linewidth,height=0.92\textheight,keepaspectratio]{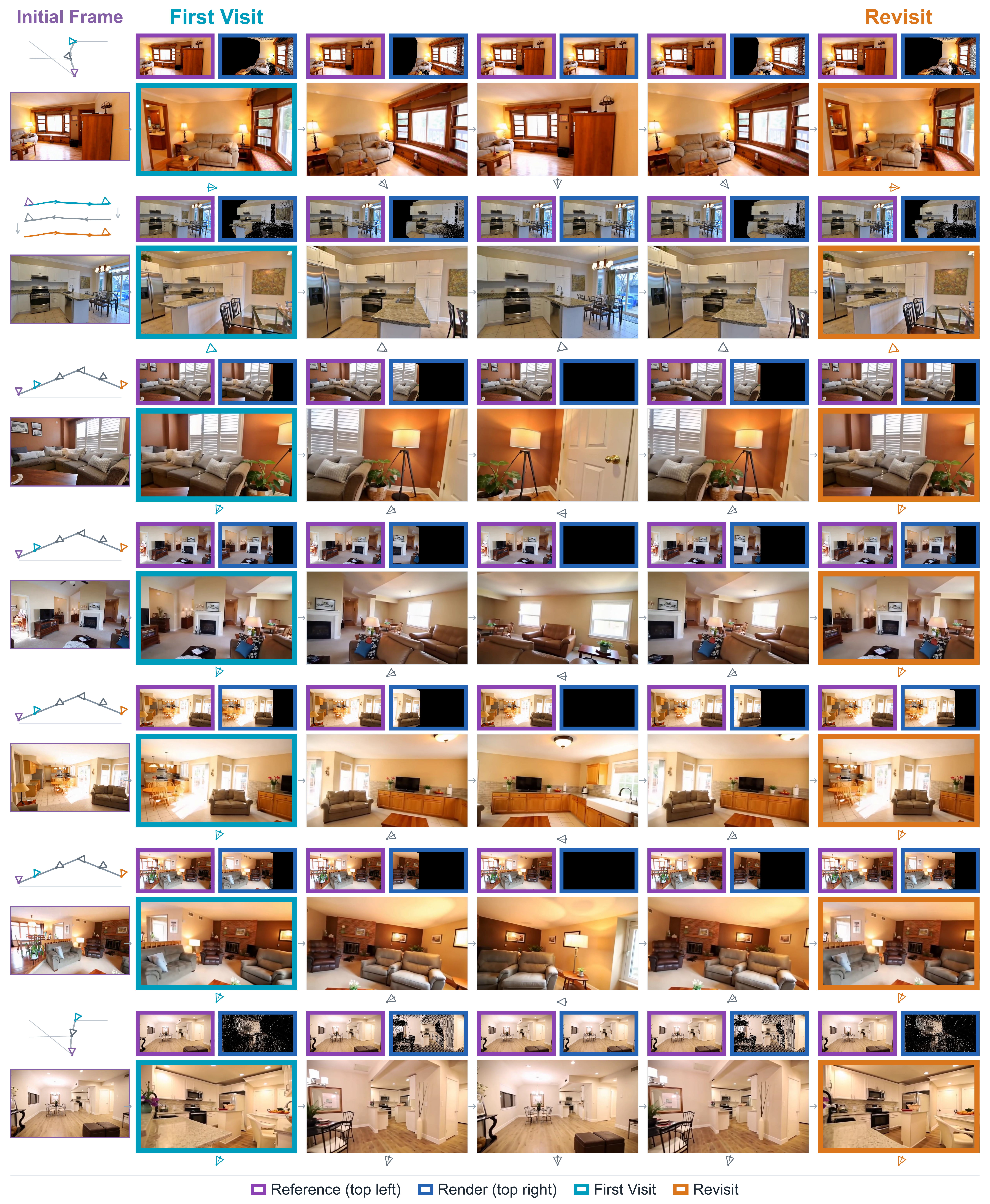}
\caption{\textbf{Additional image-to-video examples.}
Each row shows the input image and camera path, followed by five generated
views. Ref repeats the fixed input image; Render shows its warp to the
target view. Cyan and orange mark the first visit and revisit.}
\label{fig:supp_i2v_examples}
\end{minipage}\par
\setcounter{figure}{6}

\endgroup
\clearpage
\twocolumn
\raggedbottom
\fontsize{9}{10}\selectfont
\captionsetup[table]{position=top,font=footnotesize,skip=3pt}
\setlength{\textfloatsep}{4pt plus 1pt minus 1pt}
\setlength{\intextsep}{4pt plus 1pt minus 1pt}
\setlength{\floatsep}{4pt plus 1pt minus 1pt}
\setlength{\abovedisplayskip}{2pt plus 1pt minus 1pt}
\setlength{\belowdisplayskip}{2pt plus 1pt minus 1pt}
\setlength{\abovedisplayshortskip}{3pt}
\setlength{\belowdisplayshortskip}{3pt}
\makeatletter
\renewcommand\paragraph{\@startsection{paragraph}{4}{\z@}{4pt plus 1pt minus 1pt}{-1em}{\normalfont\small\bfseries}}
\makeatother

% Generated by tmp/scripts/build_supplement_20261118.py.

\begin{table}[!ht]
\centering
\caption{\textbf{TTT architecture and retrieval budget on RealEstate10K.}
Layers denotes TTT MLP depth; Frames denotes the retrieved frame count. Both blocks share the default ($^{\dagger}$); bold marks each block's best values.}
\label{tab:supp_ttt_context}
\footnotesize
\setlength{\tabcolsep}{2pt}
\begin{tabular*}{\linewidth}{@{\extracolsep{\fill}}crrrrrr@{}}
\toprule
Layers & \shortstack{MEt3R\\$\downarrow$} & \shortstack{PSNR\\(dB) $\uparrow$} & \shortstack{LPIPS\\$\downarrow$} & \shortstack{SSIM\\$\uparrow$} & \shortstack{Rot.\\($^\circ$) $\downarrow$} & \shortstack{Trans.\\$\downarrow$} \\
\midrule
1 & 0.1180 & 19.1728 & 0.2542 & 0.6691 & 7.7924 & 0.0722 \\
2$^{\dagger}$ & \textbf{0.1074} & \textbf{20.0546} & \textbf{0.2214} & \textbf{0.6986} & 10.7943 & 0.0696 \\
3 & 0.1233 & 19.1991 & 0.2535 & 0.6768 & \textbf{7.7857} & \textbf{0.0637} \\
\bottomrule
\end{tabular*}
\par\medskip
\begin{tabular*}{\linewidth}{@{\extracolsep{\fill}}crrrrrr@{}}
\toprule
Frames & \shortstack{MEt3R\\$\downarrow$} & \shortstack{PSNR\\(dB) $\uparrow$} & \shortstack{LPIPS\\$\downarrow$} & \shortstack{SSIM\\$\uparrow$} & \shortstack{Rot.\\($^\circ$) $\downarrow$} & \shortstack{Trans.\\$\downarrow$} \\
\midrule
2 & 0.1262 & 19.9983 & 0.2463 & \textbf{0.6990} & 11.9695 & 0.0792 \\
5$^{\dagger}$ & \textbf{0.1074} & \textbf{20.0546} & \textbf{0.2214} & 0.6986 & 10.7943 & \textbf{0.0696} \\
8 & 0.1857 & 17.3363 & 0.3426 & 0.6311 & \textbf{10.0251} & 0.0849 \\
\bottomrule
\end{tabular*}
\end{table}

\section{TTT Architecture and Retrieval Budget}
\label{sec:supp_ttt_context}

\paragraph{Configurations and protocol.}
We vary TTT depth and the number of retrieved frames $r$ using Wan2.1-1.3B. Table~\ref{tab:supp_ttt_context} uses the Ours row in the main paper's memory-ablation table for the default two-layer MLP with five retrieved frames. The four additional configurations are evaluated at DMD iteration 2,500 on the same 100 RealEstate10K scenes and three camera trajectories, giving 300 videos each.

We average revisit-pair scores within each video, videos within each trajectory, and the three trajectories equally. Camera evaluation uses complete videos with first-frame alignment and reference-depth scale calibration.

\paragraph{TTT architecture.}
With five retrieved frames, the two-layer MLP leads on all four revisit-consistency metrics. The three-layer variant has lower rotation and translation errors than the two-layer MLP, but scores worse on all four revisit-consistency metrics. We retain two layers as the default for revisit consistency.

\paragraph{Retrieval budget.}
With the two-layer MLP, five retrieved frames yield the best MEt3R, PSNR, LPIPS, and translation error. Increasing the retrieval budget to eight frames degrades all four revisit-consistency metrics. These results support the default five-frame retrieval budget.

\section{Experimental Settings and Evaluation}
\label{sec:supp_evaluation}
\label{sec:baseline_supplementary}

\noindent\begin{minipage}{\linewidth}
\centering
\captionsetup{hypcap=false}
\captionof{table}{\textbf{Configurations for the main-paper comparison.}}
\label{tab:supp_baseline_settings}
\footnotesize
\setlength{\tabcolsep}{1.5pt}
\renewcommand{\arraystretch}{1.0}
\begin{tabular*}{\linewidth}{@{\extracolsep{\fill}}%
  >{\raggedright\arraybackslash}p{0.29\linewidth}%
  >{\raggedright\arraybackslash}p{0.29\linewidth}%
  >{\raggedright\arraybackslash}p{0.225\linewidth}c@{}}
\toprule
Method & Base Model & Model scale & \shortstack{Denoising\\steps} \\
\midrule
DreamX-World & Wan2.2-TI2V & 5B & 4 \\
Alaya-EVOKE (Turbo) & Helios (Wan2.1-T2V) & 14B  & 3 \\
HY-WorldPlay & HunyuanVideo-1.5 & 8B & 4 \\
Infinite-World & Wan2.1-T2V & 1.3B & 30 \\
EchoWM & LTX-2.3 & $\approx$21.81B & 4 \\
LingBot-World 2.0 & Wan2.2-based & 14B & 4 \\
Lyra 2.0 & Wan2.1 & 14B  & 4 \\
Matrix-Game 3.5 & Wan2.2-TI2V & 5B & 3 \\
SANA-WM (streaming) & SANA-Video & 2.6B & 4 \\
Spatia & Wan2.2-TI2V & 5B +\newline control/LoRA & 40 \\
\midrule
Ours & Wan2.1 & 14B  & 4 \\
\bottomrule
\end{tabular*}
\end{minipage}

\paragraph{Camera errors.}
VGGT-Omega uses complete common-region videos for the main RealEstate10K baseline comparison. Estimated and target poses $\widehat T_t,T_t$ are separately aligned to their first frames:
\begin{equation}
 \widetilde T_t=\widehat T_0^{-1}\widehat T_t,
 \qquad T_t^\star=T_0^{-1}T_t.
 \label{eq:supp_camera_alignment}
\end{equation}
Let $(\widetilde R_t,\widetilde{\mathbf c}_t)$ and $(R_t^\star,\mathbf c_t^\star)$ denote their orientations and camera centers. Reference and VGGT-Omega first-frame depths $D^{r},D^{\Omega}$ are matched to common image coordinates. With $\mathcal V$ containing pixels finite and positive in both maps, the estimated centers are scaled by
\begin{equation}
 s=\operatorname{median}_{p\in\mathcal V}
 \frac{D^{r}(p)}{D^{\Omega}(p)}.
 \label{eq:supp_camera_scale}
\end{equation}
With $\Delta R_t=(R_t^\star)^\top\widetilde R_t$, rotation error in degrees and normalized translation error are
\begin{equation}
 e_{\rm rot}(t)=\frac{180}{\pi}\arccos\!\left[
 \operatorname{clip}_{[-1,1]}\!\left(
 \frac{\operatorname{tr}(\Delta R_t)-1}{2}
 \right)\right],
 \label{eq:supp_camera_rotation}
\end{equation}
\begin{equation}
 e_{\rm trans}(t)=
 \frac{\lVert s\widetilde{\mathbf c}_t-\mathbf c_t^\star\rVert_2}
 {\operatorname{median}_{p\in\Omega_0}D_0(p)}.
 \label{eq:supp_camera_translation}
\end{equation}
Here $D_0$ is the uncropped first reference depth, and $\Omega_0$ contains its finite, positive pixels. Full-video camera scores average all frames, including the first.

\paragraph{Evaluation protocol.}
For the external baseline comparison, we map each baseline's recorded image preprocessing transforms to source-image coordinates and use the intersection of the retained regions as a fixed common evaluation region. PSNR, LPIPS, and SSIM use this region resampled to $832\times480$ with bicubic interpolation; MEt3R uses $256\times256$. For a crop $(x_0,y_0,w_c,h_c)$ in source-image coordinates resized to $W\times H$, the corresponding geometric intrinsics are
\begin{equation}
 K'=AK,\qquad
 A=\begin{bmatrix}
 W/w_c&0&-Wx_0/w_c\\
 0&H/h_c&-Hy_0/h_c\\
 0&0&1
 \end{bmatrix},
 \label{eq:supp_crop_intrinsics}
\end{equation}
where $K$ denotes the source-image intrinsics. This transformation describes the imaging geometry after cropping and resizing.

Revisit pairs are selected from target camera poses, requiring a rotation difference of at most $0.1^\circ$, a camera-center distance of at most $10^{-5}$ in stored trajectory units, and a frame-index separation of at least two. PSNR, AlexNet LPIPS, and SSIM compare the generated frames in each pair to measure revisit consistency. MEt3R uses the same pair list and averages the two directional scores.

\paragraph{Interactive Performance and Sequence-Length Scaling.}
We evaluate inference on eight NVIDIA L20X GPUs at $832\times480$ with batch size one, using full TTT and history retrieval, FlashAttention-3, compilation, and TAE encoding/decoding. All measurements are performed after warmup. The accelerated 14B live demo achieves 16.90 browser frame updates per second in a two-scene test.

For offline generation, increasing the sequence length from 249 to 501 frames increases runtime from 5.811 to 11.491\,s for 1.3B and from 13.951 to 27.839\,s for 14B. Throughput remains comparable at 42.85--43.60 FPS and 17.85--18.00 FPS, respectively. Results are averaged over three scenes with three repetitions each and include input transfer, point-cloud rendering, conditioning preparation, generation, and output decoding. The TTT-state dimensions and maximum historical retrieval budget remain fixed.

\clearpage

\end{document}